\documentclass[10pt,twocolumn,letterpaper]{article}

\usepackage[pagenumbers]{cvpr} 

\usepackage[table]{xcolor}
\usepackage{tabularx}

\usepackage{amsmath}
\usepackage{algorithm}
\usepackage{algpseudocode}

\usepackage{pifont}
\newcommand{\cmark}{\ding{51}}
\newcommand{\xmark}{\ding{55}}

\usepackage{enumitem}

\newcommand{\ours}{BRIDGE\xspace}
\newcommand{\oursfull}{\underline{B}inding and \underline{R}econstruction for \underline{I}n-context \underline{D}emonstration-\underline{G}uided \underline{E}xecution\xspace}

\newcommand{\compone}{DemoBind\xspace}
\newcommand{\comptwo}{DARE\xspace}
\newcommand{\comptwofull}{\underline{D}emonstration \underline{A}ction \underline{RE}construction\xspace}

\newcommand{\piofive}{$\pi_{\text{0.5}}$\xspace}

\newcommand{\std}[1]{{\footnotesize\color{gray}$\pm$#1}}

\definecolor{cvprblue}{rgb}{0.21,0.49,0.74}
\usepackage[pagebackref,breaklinks,colorlinks,allcolors=cvprblue]{hyperref}
\title{Bind-and-Reconstruct Post-Training for VLA In-Context Learning}

\author{
Taewook Kang$^{1}$ \quad
Minjae Lee$^{1}$ \quad
Minjae Lee$^{2,\diamond}$ \quad
Jonghyun Choi$^{1,\dagger}$\\
$^{1}$Seoul National University \quad
$^{2}$Georgia Institute of Technology\\
{\tt\small tw.kang@snu.ac.kr, mj1020@snu.ac.kr, mlee745@gatech.edu, jonghyunchoi@snu.ac.kr}
}

\begin{document}
\maketitle

{\renewcommand{\thefootnote}{\ensuremath{\diamond}}%
 \footnotetext{Work done while at Seoul National University.}}%
{\renewcommand{\thefootnote}{\fnsymbol{footnote}}%
 \footnotetext[2]{JC is with ECE, IPAI and ASRI in SNU and a corresponding author.}}
 
\begin{abstract}
Vision-Language-Action (VLA) policies are fine-tuned to perform new tasks.
However, fine-tuning for each newly encountered task incurs cumulative computational costs and task execution delays.
Recent approaches thus enable In-Context Learning (ICL) in VLA policies through post-training, since pretrained VLA policies do not readily support ICL.
Yet these approaches do not fully utilize demonstration information given as context, limiting task adaptation.
To address this, we propose \ours~(\oursfull), a post-training recipe that enhances the use of multimodal information in demonstrations by (1) binding action tokens to observation and instruction tokens within each demonstration to better capture their mappings and (2) reconstructing demonstration actions to encourage the use of demonstration information when predicting actions for the query.
Experiments on multiple VLA backbones and benchmarks show that \ours enables effective adaptation to new tasks, making use of multimodal information and outperforming state-of-the-art VLA ICL methods.
\end{abstract}

\section{Introduction}
\label{sec:intro}

Vision-Language-Action (VLA) policies~\cite{zitkovich2023rt2,kim2024openvla,bjorck2025gr00t,intelligence2025pi05} acquire diverse robotic skills through pretraining on robot data~\cite{walke2023bridgedata,o2024oxe,khazatsky2024droid}.
Yet they still struggle to perform new tasks~\cite{sridhar2025ricl,fu2025icrt,jang2026ravla,gu2025safe,fang2025intention} without fine-tuning.
In practice, robots continuously face new tasks, making rapid adaptation essential~\cite{fu2025icrt,finn2017metail}.
However, fine-tuning the policy for every new task repeatedly incurs computational overhead and delays task execution until training finishes.
We therefore study how robots can adapt to new tasks at test time without further parameter updates.

\begin{figure}[t]
    \centering
    \includegraphics[width=\linewidth]{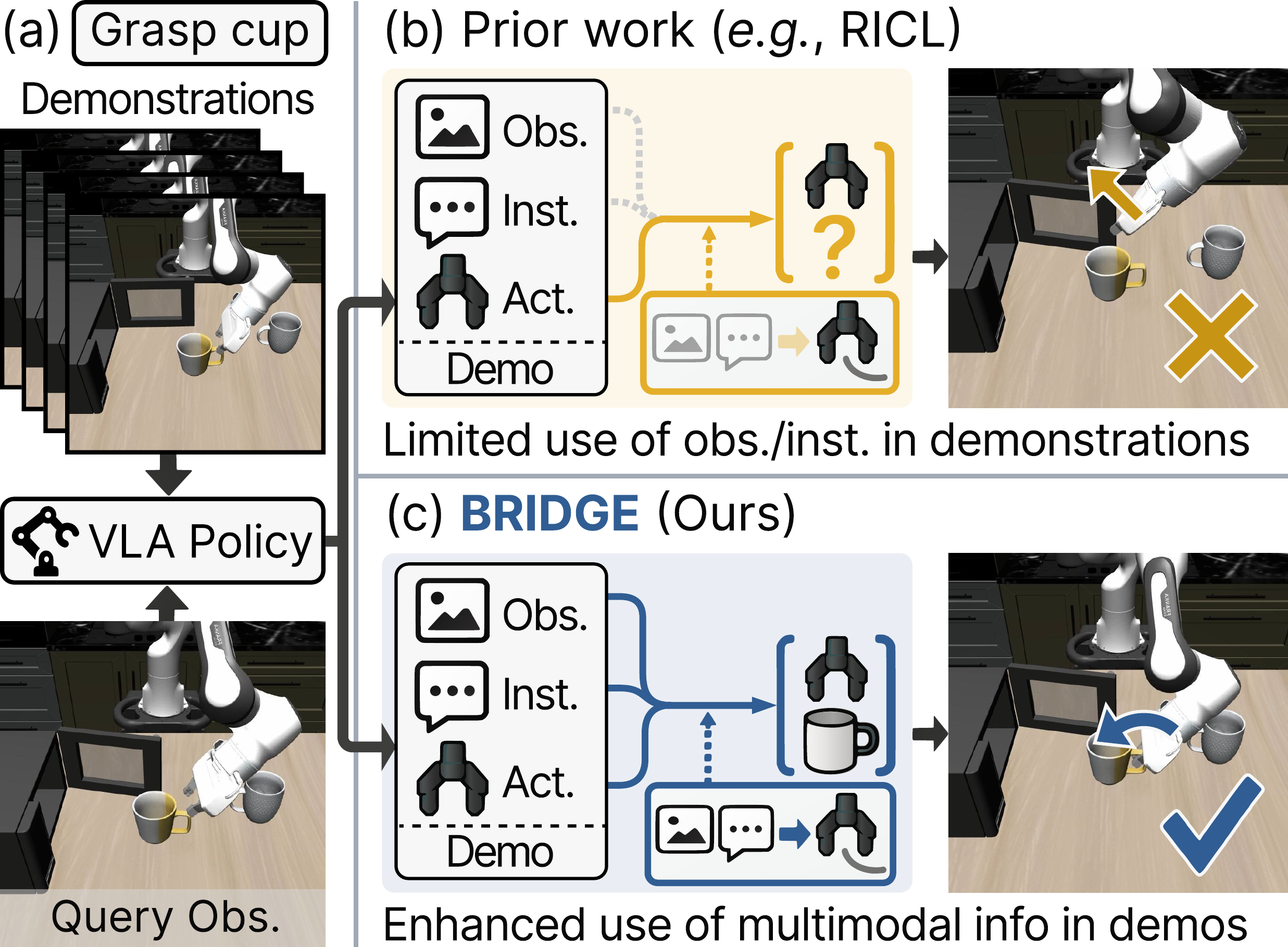}
    \caption{
        \textbf{\ours learns to use multimodal information in demonstrations for VLA in-context learning.}
        (a) We provide demonstrations as context to make VLA policies adapt to new tasks.
        (b) Prior work may underuse demonstration observations and instructions and rely on actions, limiting how it applies demonstration information to the query.
        (c) \ours enhances the use of multimodal demonstration information for task adaptation.
    }
    \label{fig:teaser}
\end{figure}

Specifically, we explore In-Context Learning (ICL)~\cite{brown2020icl} for VLA policies.
Alongside the current observation and language instruction (\ie, query), we provide robot demonstration samples similar to the query to guide action prediction for new tasks, without further parameter updates~\cite{sridhar2025ricl}.
To effectively leverage these demonstrations, VLA policies must perform two functions well: (1) understand each demonstration's task by inferring how its observation and instruction map to its action, and (2) use this understanding to predict actions for the query.
For example, given a demonstration that illustrates a feasible approach direction and grasp point for a yellow cup, VLA policies should first understand its approach and grasp strategy and then adapt it to successfully grasp the cup~(\cref{fig:teaser}~(a)).

Prior work~\cite{sridhar2025ricl,jang2026ravla,park2026recap} enables ICL in VLA policies through post-training since pretrained VLA policies cannot readily use demonstrations as context~\cite{sridhar2025ricl}.
These methods simply prepend demonstrations and supervise only the query action.
However, this may not sufficiently encourage VLA policies to perform the two aforementioned functions, leading to the underuse of multimodal demonstration information.
First, merely prepending demonstrations to the query provides limited guidance for learning the input--action mapping within each demonstration (\ie, how its action follows from its own observation and instruction).
Second, supervising only the query action provides only indirect guidance for learning the demonstration representations read by the policy's action head for demonstration-to-query transfer (\ie, transferring task-relevant information from demonstrations to the query)~\cite{yarats2021sacae,wang2025ross}.
Considering that even Multimodal LLMs (MLLMs), which acquire ICL implicitly from large-scale interleaved image--text pretraining, often underuse visual information in demonstrations~\cite{baldassini2024makes,chen2025can} and rely on their text labels~\cite{baldassini2024makes}, VLA policies post-trained this way on far less data may also underuse observations and instructions in demonstrations, relying mainly on their action labels~(\cref{fig:teaser}~(b)).

To address this, we propose \textbf{\ours}~(\oursfull), a post-training recipe for VLA ICL with an emphasis on the use of multimodal demonstration information~(\cref{fig:teaser}~(c)).
\ours has two components, \compone and \comptwo.
First, \textbf{\compone} encourages the policy to learn the mapping from each demonstration's observation and instruction to its action~\cite{li2025taco,wang2026whymultimodal} through a dedicated cross-attention pathway that binds each action token to its own observation and instruction tokens.
Second, \textbf{\comptwo}~(\comptwofull) helps the policy represent demonstrations so that their task information transfers to query-action prediction~\cite{hendel2023taskvector,han2025taskencoding}.
It lets the features preceding each demonstration action attend to that action, which holds task information~\cite{wang2023label,wang2026whymultimodal}.
Then, it reconstructs the action from these features without the action tokens using the action head shared with query-action prediction, encouraging these features to absorb task information and carry it to the query.

\ours outperforms baselines across multiple VLA backbones in simulation and real-world benchmarks.
Further analysis suggests that \ours leverages information from all demonstration modalities during ICL, whereas existing VLA ICL methods make little use of demonstration observations and instructions. 
Moreover, \ours maintains higher success rates even with smaller demonstration pools and less similar demonstrations, while both components contribute to improved task adaptation.

\section{Related Work}
\label{sec:related_work}

\paragraph{Test-time adaptation of VLA policies.}
\label{subsec:tta}
While VLA policies~\cite{zitkovich2023rt2,kim2024openvla,bjorck2025gr00t,intelligence2025pi05} perform well on training tasks, they often struggle with new tasks~\cite{gu2025safe}.
Test-time scaling methods~\cite{kwok2026covervla,yang2025tacovla,kwok2025robomonkey} adapt by sampling and selecting the policy's own actions without parameter updates, but their gains depend on whether the policy can already generate suitable actions for new tasks.
In contrast, we aim for VLA ICL, where the policy adapts to new tasks using task-specific guidance from task-relevant demonstrations given as context.

As in LLMs~\cite{brown2020icl} and MLLMs~\cite{alayrac2022flamingo}, ICL enables VLA policies to perform tasks from demonstrations as context that pairs observations and instructions with actions.
Yet VLA policies do not readily exhibit this ability~\cite{sridhar2025ricl}, as they are usually trained without demonstration context.
To enable ICL in VLA policies, RICL~\cite{sridhar2025ricl}, RA-VLA~\cite{jang2026ravla}, and ReCAP~\cite{park2026recap} post-train pretrained VLA policies to condition action generation on retrieved demonstrations.
However, their policy-training objectives provide limited guidance for learning input--action mappings within demonstrations and transferring task-relevant information to query-action prediction.
In contrast, \ours binds each demonstration's action tokens to its own observation and instruction and uses action reconstruction to improve the policy's use of demonstration information for action generation.

\begin{figure*}[!t]
    \centering
    \includegraphics[width=1.0\textwidth]{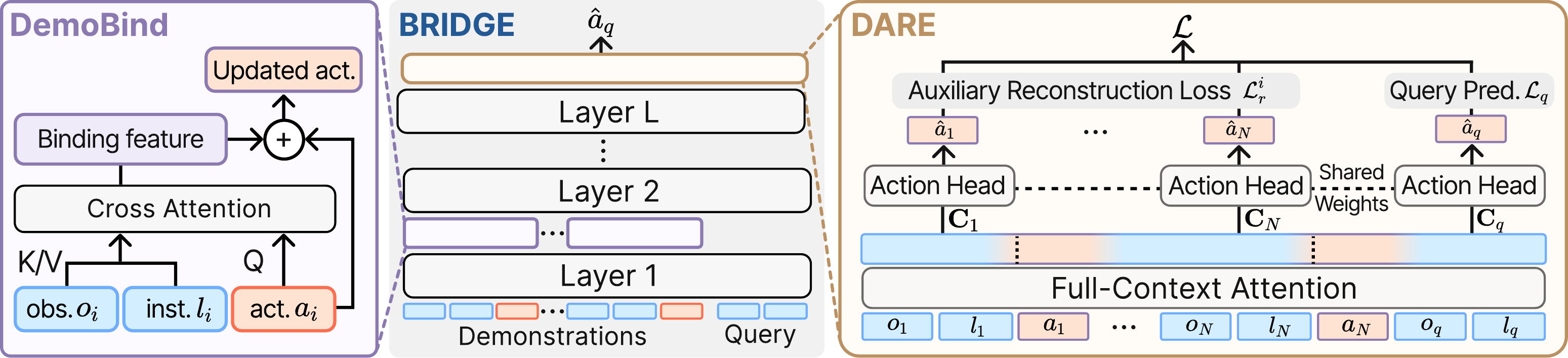}
    \caption{
    \textbf{Overview of \ours.}
    (Middle) \ours post-trains VLA policies for ICL.
    (Left) \compone binds each demonstration's action tokens $a_i$ (Q) to its observation and instruction tokens $o_i$, $l_i$ (K/V) through a dedicated cross-attention pathway.
    (Right) \comptwo trains demonstration representations through auxiliary action reconstruction with the shared action head.
    After full-context attention mixes all features, reconstruction reads only the prefix $\mathbf{C}_i$ preceding the target action tokens; query prediction $\hat{a}_q$ reads the full sequence $\mathbf{C}_q$.
    }
    \label{fig:method}
\end{figure*}

\paragraph{Demonstration use in MLLM ICL.}
\label{subsec:demo-understanding}
Recent studies identify input--output mappings (\eg, mapping an image and a question to an answer) in demonstrations as important for MLLM ICL~\cite{li2025advancing,li2025taco,wang2026whymultimodal}.
However, MLLMs often rely on textual patterns while underusing visual information in demonstrations~\cite{baldassini2024makes,chen2025can}.
Prior work addresses this by enhancing attention to visual tokens~\cite{chen2025dara,li2026make,seo2026visual} or extracting task-relevant information through representation shifts and task vectors~\cite{jiang2025mimic,ma2026and}.
However, these methods provide limited guidance for learning to transfer task-relevant information from demonstrations to query prediction, which is particularly important for VLA policies with weak pretrained ICL capabilities~\cite{sridhar2025ricl}.
\ours, in contrast, models input--action mappings within demonstrations and learns representations that facilitate the transfer of task-relevant information to query-action prediction.

\section{Problem Setup}
\label{sec:problem_setup}

\subsection{VLA In-Context Learning}
\label{subsec:in_context_learning}

We define \emph{VLA in-context learning} as adapting a pretrained VLA policy to a target task using demonstrations as context.
Here, demonstrations are recorded executions of the target task, and the query is the current observation and instruction for which the policy predicts an action.
Each demonstration sample $d_i = (o_i, l_i, a_i)$ at a single timestep consists of an observation $o_i$ (\eg, third-person and wrist-camera images), a language instruction $l_i$, and an action chunk $a_i$.
The ordered context of $N$ demonstration samples is $\mathcal{D} = (d_1, \ldots, d_N)$.
Given $\mathcal{D}$, the query observation $o_q$, and the language instruction $l_q$, the VLA policy $\pi_\theta$ predicts the query action chunk through the vision--language backbone and the action head:
\begin{equation}
    \hat{a}_q = \pi_\theta(\mathcal{D}, o_q, l_q).
\end{equation}
At every inference step, we retrieve a new context $\mathcal{D}$ from the target task's retrieval pool for the current query and predict the next action chunk.

\subsection{Post-Training and Evaluation}
\label{subsec:training_evaluation}
Pretrained VLA policies are typically trained without context and may lack in-context adaptation capabilities~\cite{sridhar2025ricl}.
We therefore post-train the policy for demonstration-conditioned action prediction.

\paragraph{Task split.}
We post-train on tasks $\mathcal{T}_{\mathrm{train}}$ and evaluate on a disjoint set of tasks $\mathcal{T}_{\mathrm{test}}$, where $\mathcal{T}_{\mathrm{train}} \cap \mathcal{T}_{\mathrm{test}} = \emptyset$.
Following RICL~\cite{sridhar2025ricl}, we construct a retrieval pool for each task using observation--instruction--action samples extracted from its demonstration trajectories at each timestep.

\paragraph{Post-training.}
The policy is optimized to predict query actions given the current observation, instruction, and retrieved demonstrations.
For each training query, we retrieve the $N$ nearest demonstration samples from the corresponding task's retrieval pool based on the $\ell_2$ distance between query and demonstration image features.
These features are extracted from a designated RGB camera view using an off-the-shelf visual encoder.
The retrieved samples are ordered from nearest to farthest.
We exclude samples from the query’s own trajectory during retrieval.

Observations and instructions are encoded by the pretrained vision--language backbone.
Since vision--language backbones usually do not take actions as input, we use an action projector that maps each demonstration action chunk to $M$ tokens in the backbone embedding space, following prior work~\cite{fu2025icrt,shah2026mimicdroid}.
The action projector is trained from scratch, end-to-end with the policy.

\paragraph{Evaluation.}
We evaluate on tasks $\mathcal{T}_{\mathrm{test}}$ using the same demonstration and query construction procedure as in post-training, retrieving demonstrations from each target task's pool.
Policy parameters $\theta$ remain fixed during inference.


\section{Approach}
\label{sec:approach}

Most VLA policies do not readily support ICL, \ie, adapting to new tasks using demonstrations as context~\cite{sridhar2025ricl}.
Prior work on post-training for this ability prepends demonstrations to the query and supervises only the query action~\cite{sridhar2025ricl}.
From this signal alone, the policy must learn both how to understand each demonstration's multimodal information and how to represent demonstrations for query-action prediction.
To address this, we introduce \textbf{\ours}~(\oursfull), a post-training recipe that modifies both the architecture and the training objective with two components.
\textbf{\compone}~(\cref{subsec:comp1}) maps each demonstration's observation and instruction representations to its own action representations to help the policy understand multimodal information in each demonstration.
\textbf{\comptwo}~(\cref{subsec:comp2}) adds an auxiliary objective that reconstructs demonstration actions to shape demonstration representations for query-action prediction.
\Cref{fig:method} summarizes our approach.

\subsection{\compone}
\label{subsec:comp1}

In MLLM ICL, demonstrations convey a task through the mapping from their inputs to their outputs (\ie, labels)~\cite{hendel2023taskvector,li2025taco}.
Information about this mapping is aggregated in label tokens~\cite{wang2023label,wang2026whymultimodal}, and the query prediction draws on them~\cite{wang2023label}.
In VLA ICL, action tokens serve as labels, so they are expected to carry information about the mapping from each observation and instruction to its action.
However, post-training by merely prepending demonstrations~\cite{sridhar2025ricl,jang2026ravla,park2026recap} may not sufficiently encourage action tokens to capture this mapping.
It can rather limit the use of multimodal information~(\cref{tab:modality,fig:retrieval-rank}).
We thus introduce \textbf{\compone}, a dedicated pathway that binds each demonstration's action tokens to its own observation and instruction tokens to encourage demonstration understanding.

Specifically, at each language layer $k=1, \ldots, L$ in the vision--language backbone, \compone applies cross-attention~\cite{vaswani2017transformer} with action tokens as queries $\text{Q}$ and observation and instruction tokens from the same demonstration as keys $\text{K}$ and values $\text{V}$.
Let $\mathbf{h}_i^{o,k}$, $\mathbf{h}_i^{l,k}$, and $\mathbf{h}_i^{a,k}$ denote the observation, instruction, and action token representations of demonstration $i$ output by layer $k$, respectively.
We compute the binding feature $\mathbf{b}_i^k$ as
\begin{equation}
\label{eq:bindingfeature}
    \mathbf{b}_i^k =
    \operatorname{CrossAttn}_k
    \left(
    \text{Q}=\mathbf{h}_i^{a,k},
    \text{K/V}=\left[\mathbf{h}_i^{o,k};\mathbf{h}_i^{l,k}\right]
    \right),
\end{equation}
where $[\,;\,]$ denotes concatenation along the token dimension.
Each layer $k$ has its own $\operatorname{CrossAttn}_k$, and its weights are shared across all demonstrations.

We then update the demonstration action representations via a gated residual connection and layer normalization $\operatorname{LN}$:
\begin{equation}
    \tilde{\mathbf{h}}_i^{a,k} = \mathbf{h}_i^{a,k} + \gamma_k\operatorname{LN}\left(\mathbf{b}_i^k\right),
\end{equation}
where $\gamma_k$ is a zero-initialized learnable gate that preserves the original representations at initialization~\cite{alayrac2022flamingo,zhang2024llamaadapter}.
Each \compone module reuses the attention projections of the same backbone layer and adds a separate adapter.
\compone and the backbone are trained jointly, while gradients from \compone are stopped at its inputs and the reused backbone weights to limit interference between learning input--action mappings and adapting the backbone~\cite{bergner2025token,driess2025knowledge}.

The updated action representations $\tilde{\mathbf{h}}_i^{a,k}$ are then passed to the next layer $k+1$, allowing the query to attend to demonstration actions bound to their corresponding observations and instructions.

\subsection{\comptwo~(\comptwofull)}
\label{subsec:comp2}

Beyond binding each action to its inputs within each demonstration, the policy can benefit from learning to represent the task information within demonstrations and facilitate its transfer to query-action prediction~\cite{hendel2023taskvector,han2025taskencoding}.
Prior work~\cite{sridhar2025ricl,park2026recap,jang2026ravla} supervises only query-action prediction, which provides indirect supervision for demonstration representations.
To encourage context representations to retain information useful for the main task, prior work in other domains adds auxiliary losses that reconstruct the context~\cite{yarats2021sacae,wang2025ross}.
Inspired by this, we introduce \textbf{\comptwo}~(\comptwofull), an auxiliary loss that reconstructs each demonstration action from the features preceding its action tokens in the context.
This loss encourages these features to absorb the task information in the action tokens enriched by \compone~(\cref{subsec:comp1}) and carry it to query-action prediction.

We first apply full-context attention to allow the vision--language backbone feature tokens (\eg, the last-layer features in GR00T~\cite{bjorck2025gr00t}) to attend to one another before being passed to the action head, so that the features preceding each demonstration action can receive information from it.
For each demonstration, we reconstruct its action with the action head, restricting the head's readout to the resulting features preceding the target action tokens.
Excluding the target action tokens prevents the head from recovering the action from them alone, so the preceding features are trained to hold information about the action and task information.
We share the head between reconstruction and query-action prediction, encouraging the task information to be represented in a form that the head can use for the query~\cite{ge2024icae}.
Reconstruction encourages the context features to hold task information, while query-action supervision simultaneously guides the policy in using this information for the current observation and instruction.

Let $\mathbf{C}_q=[\mathbf{c}_1^o;\mathbf{c}_1^l;\mathbf{c}_1^a;\ldots;\mathbf{c}_q^o;\mathbf{c}_q^l]$ denote the features obtained by applying full-context attention to all vision--language backbone token features $\mathbf{h}$ passed to the action head, where $\mathbf{c}_i^m$ denotes the representation of modality $m\in\{o,l,a\}$ for demonstration $i$ or the query in $\mathbf{C}_q$.
For demonstration $i$, the action head reads the features in $\mathbf{C}_q$ up to its instruction tokens for reconstruction:
\begin{equation}
\label{eq:context}
    \mathbf{C}_i =
    [\mathbf{c}_1^o;\mathbf{c}_1^l;\mathbf{c}_1^a;
    \ldots;
    \mathbf{c}_i^o;\mathbf{c}_i^l].
\end{equation}
This selection excludes the target action tokens, so information about $a_i$ reaches $\mathbf{C}_i$ only through attention.
Reconstruction thus trains the context features in $\mathbf{C}_i$, rather than the target action tokens, to carry information about $a_i$.

We define the demonstration reconstruction loss $\mathcal{L}_{\mathrm{r}}^i$ and the query-action prediction loss $\mathcal{L}_{\mathrm{q}}$ as
\begin{equation}
    \begin{aligned}
    \mathcal{L}_{\mathrm{r}}^i
    &= \mathcal{L}_{\pi_\theta}(a_i;\,\mathbf{C}_i), \\
    \mathcal{L}_{\mathrm{q}}
    &= \mathcal{L}_{\pi_\theta}(a_q;\,\mathbf{C}_q),
    \end{aligned}
\end{equation}
where $\mathcal{L}_{\pi_\theta}$ denotes the original action-training loss of the policy~$\pi_\theta$ (\eg, flow-matching loss~\cite{bjorck2025gr00t,intelligence2025pi05}).

Finally, we combine these losses into a joint training loss $\mathcal{L}$ and minimize it:
\begin{equation}
\label{eq:final-loss}
    \mathcal{L}
    =
    \mathcal{L}_{\mathrm{q}}
    +
    \frac{\lambda}{N}
    \sum_{i=1}^{N}\mathcal{L}_{\mathrm{r}}^i,
\end{equation}
where $\lambda$ is a weighting coefficient and $N$ is the number of demonstrations.
Note that all reconstructions and the query prediction reuse features from a single vision--language backbone forward pass and share the same action head.
At inference, only the final query action is predicted.

\section{Experiments}
\label{sec:experiments}

\subsection{Experimental Setup}
\label{subsec:setup}

\paragraph{VLA policies.}
We primarily conduct experiments with GR00T N1.7~\cite{bjorck2025gr00t}.
Additionally, we use \piofive~\cite{intelligence2025pi05} to assess applicability across VLA backbones.

\paragraph{Baselines.}
We mainly compare our method with (1) Supervised Fine-Tuning (SFT) on the post-training dataset, (2) CoVer-VLA~\cite{kwok2026covervla} for test-time scaling using rephrased language instructions, and (3) RICL~\cite{sridhar2025ricl}, RA-VLA~\cite{jang2026ravla}, and ReCAP~\cite{park2026recap} for VLA ICL.
We also evaluate DARA~\cite{chen2025dara} and MimIC~\cite{jiang2025mimic} to assess whether MLLM ICL methods are effective for VLA policies.
All baselines use the authors' code adapted to our setup.

\paragraph{Simulation setup.}
We evaluate on LIBERO~\cite{liu2023libero} and RoboTwin 2.0~\cite{chen2026robotwin}, reporting success rates (\%).
LIBERO is a tabletop manipulation benchmark with five task suites covering diverse scenes, using a single-arm Franka Panda robot.
We post-train on LIBERO-90 and evaluate on four task suites held out during post-training: Spatial, Object, Goal, and Long.
RoboTwin 2.0 is a bimanual manipulation benchmark with varied initial object configurations.
We use the AgileX ALOHA robot, post-training on ten tasks and evaluating on seven held-out tasks.
Task lists and selection criteria are provided in~\cref{appx:robotwin_setup}.

We evaluate each task over 50 rollouts per seed and report average success rates across three different evaluation seeds.\footnote{Due to space constraints, we report detailed results with standard deviations in~\cref{appx:detailed_results,appx:ablation_detail}.}
For demonstration retrieval, we use the third-person camera in LIBERO and the head camera in RoboTwin 2.0.

\paragraph{Real-world setup.}
We use a single UR10e robot equipped with a Robotiq 2F-85 gripper.
The policy receives third-person and wrist-camera observations, with the third-person view used for demonstration retrieval.
We use four post-training tasks and three held-out tasks.
For each task, we collect 24 demonstration trajectories, with two trajectories for each of 12 initial object configurations.
We report mean success scores (\%) with partial credit over 24 rollouts per task.
The evaluation protocol and scoring rubrics are provided in~\cref{appx:realworld_setup,tab:rubric}.

\paragraph{Implementation details.}
We post-train each policy from its pretrained checkpoint for $5{,}000$ steps ($25{,}000$ for SFT to match the input-token budget) with a batch size of 128 and its default learning rate, and evaluate the final checkpoints.
We use four demonstration samples ($N=4$) as context.
Unless otherwise specified, we use GR00T N1.7, and each task’s retrieval pool contains all of its demonstrations.
In \ours, we apply separate LoRA~\cite{hu2022lora} modules to the vision--language backbone and \compone, and train them jointly with the action projector, while fully fine-tuning the action head.
The backbone and \compone LoRA modules use rank 8, with $\alpha=16$ and 8, respectively.
We set $\lambda=4.0$ in~\cref{eq:final-loss}.
Following RICL~\cite{sridhar2025ricl}, we retrieve demonstrations using an off-the-shelf DINOv2~\cite{oquab2023dinov2} encoder.
See~\cref{appx:ours,appx:implementation_details,appx:hyperparam} for further details.

\subsection{Simulation Experiments}
\label{subsec:simulation_results}

\paragraph{\ours outperforms baselines across benchmarks.}

\begin{table}[t]
    \centering
    \caption{\textbf{Success rates (\%) on LIBERO with GR00T N1.7.} 
    Policies are post-trained on LIBERO-90 and evaluated on four held-out task suites. 
    Best and second-best results are \textbf{bold} and \underline{underlined}, respectively.
    Results are averaged over three seeds.}
    \label{tab:main}
    
    \resizebox{\linewidth}{!}{%
    \begin{tabular}{lccccc}
    \toprule
    
    Method
    & Spatial
    & Object
    & Goal
    & Long
    & Avg. \\
    \midrule
    
    SFT (Post-Train Set)
    & 21.1 & 17.3 & 21.9 & 10.3 & 17.6 \\

    \rowcolor{gray!15}
    \multicolumn{6}{l}{\emph{MLLM In-Context Learning Methods}} \\

    MimIC {\footnotesize \color{blue}{(CVPR25)}}
    & 0.2 & 5.4 & 10.6 & 1.1 & 4.3 \\

    DARA {\footnotesize \color{blue}{(COLM25)}}
    & 43.7 & 25.7 & 36.7 & 7.0 & 28.3 \\

    \rowcolor{gray!15}
    \multicolumn{6}{l}{\emph{VLA Test-Time Adaptation Methods}} \\

    RICL {\footnotesize \color{blue}{(CoRL25)}}
    & \underline{48.2} & \underline{55.8} & 41.3 & \underline{15.1} & \underline{40.1} \\

    RA-VLA {\footnotesize \color{blue}{(ICML26)}}
    & 41.5 & 39.5 & 38.8 & 8.1 & 32.0 \\

    CoVer-VLA {\footnotesize \color{blue}{(ECCV26)}}
    & 30.7 & 13.9 & 13.6 & 5.0 & 15.8 \\

    ReCAP {\footnotesize \color{blue}{(NeurIPSW26)}}
    & 37.8 & 48.4 & \underline{53.7} & 13.7 & 38.4 \\
    
    \rowcolor{cvprblue!10}
    \ours (Ours)
    & \textbf{71.9} & \textbf{76.3} & \textbf{59.5} & \textbf{38.3} & \textbf{61.5} \\
    
    \bottomrule
    \end{tabular}%
    }
\end{table}

\begin{table}[t]
\centering
\caption{\textbf{Success rates (\%) on RoboTwin 2.0 with GR00T N1.7.} 
Policies are post-trained on ten tasks and evaluated on seven held-out tasks in two categories (task counts in parentheses).
Best and second-best results are \textbf{bold} and \underline{underlined}, respectively. 
Results are averaged over three seeds.}
\label{tab:robotwin}

\resizebox{\linewidth}{!}{%
\begin{tabular}{lccc}
\toprule

Method
& MoveObj. (3)
& Manipulate (4)
& Avg. \\
\midrule

SFT (Post-Train Set)
& 0.0 & 24.2 & 13.8 \\

RICL {\footnotesize \color{blue}{(CoRL25)}}
& \underline{16.7} & \underline{28.3} & \underline{23.3} \\

RA-VLA {\footnotesize \color{blue}{(ICML26)}}
& 2.2 & 20.3 & 12.6 \\

CoVer-VLA {\footnotesize \color{blue}{(ECCV26)}}
& 0.0 & 20.3 & 11.6 \\

ReCAP {\footnotesize \color{blue}{(NeurIPSW26)}}
& 14.7 & 19.7 & 17.5 \\

\rowcolor{cvprblue!10}
\ours (Ours)
& \textbf{18.7} & \textbf{38.5} & \textbf{30.0} \\

\bottomrule
\end{tabular}%
}

\end{table}

Our method achieves the highest average success rates among the methods on LIBERO~(\cref{tab:main}) and RoboTwin 2.0~(\cref{tab:robotwin}), showing consistent improvements across diverse held-out tasks.
\ours improves average success rates over the strongest baseline by 21.4 percentage points on LIBERO and 6.7 percentage points on RoboTwin 2.0.
We omit MimIC and DARA from the RoboTwin 2.0 experiments due to their limited performance on LIBERO.

DARA and MimIC show degraded performance compared to the VLA ICL baselines, suggesting that ICL methods for MLLMs may not transfer effectively to VLA policies. 
SFT and CoVer-VLA struggle on held-out tasks, suggesting that language instructions alone may not provide sufficient task-specific guidance.
For example, on the MoveObj. tasks in RoboTwin 2.0, SFT and CoVer-VLA fail to complete any task, whereas methods using demonstrations can complete these tasks.

\paragraph{\ours is effective across VLA backbones.}

\begin{table}[t]
\centering
\caption{
\textbf{Success rates (\%) on LIBERO with \piofive.}
Policies are post-trained on LIBERO-90 and evaluated on four held-out task suites.
Best and second-best results are \textbf{bold} and \underline{underlined}, respectively.
Results are averaged over three seeds.}
\label{tab:pi05}

\resizebox{\linewidth}{!}{%
\begin{tabular}{lccccc}
\toprule

Method
& Spatial
& Object
& Goal
& Long
& Avg. \\
\midrule

SFT (Post-Train Set)
& 46.7 & 2.4 & \underline{35.2} & 14.1 & 24.6 \\

RICL {\footnotesize \color{blue}{(CoRL25)}}
& 37.9 & \underline{24.9} & 25.9 & 15.3 & 26.0 \\

RA-VLA {\footnotesize \color{blue}{(ICML26)}}
& 9.5 & 4.3 & 15.4 & 3.1 & 8.1 \\

CoVer-VLA {\footnotesize \color{blue}{(ECCV26)}}
& \underline{48.7} & 5.5 & 33.8 & 13.7 & 25.4 \\

ReCAP {\footnotesize \color{blue}{(NeurIPSW26)}}
& 31.7 & \textbf{37.6} & 30.3 & \underline{26.0} & \underline{31.4} \\

\rowcolor{cvprblue!10}
\ours (Ours)
& \textbf{52.5} & 22.2 & \textbf{38.2} & \textbf{27.1} & \textbf{35.0} \\

\bottomrule
\end{tabular}%
}

\end{table}

Beyond GR00T N1.7, we evaluate \ours on another widely used VLA policy, \piofive, with the same LIBERO setup.
\Cref{tab:pi05} shows that \ours achieves the highest average success rate, exceeding the strongest baseline (ReCAP) by 3.6 percentage points.
These results support the effectiveness of our post-training approach across different VLA backbones.

\subsection{Real-World Experiments}
\label{subsec:realworld_results}

\begin{table}[t]
\centering
\caption{
\textbf{Success scores (\%) on a real-world UR10e robot with GR00T N1.7.} 
Policies are post-trained on four tasks and evaluated on three held-out tasks.
Best and second-best results are \textbf{bold} and \underline{underlined}, respectively. 
}
\label{tab:realworld}

\resizebox{\linewidth}{!}{%
\begin{tabular}{lcccc}
\toprule

Method
& PnPLemon
& StackCube
& PressStapler
& Avg. \\
\midrule

SFT (Post-Train Set)
& 51.0 & 16.7 & 24.0 & 30.6 \\

RICL {\footnotesize \color{blue}{(CoRL25)}}
& \underline{78.1} & 15.6 & \underline{42.7} & \underline{45.5} \\

RA-VLA {\footnotesize \color{blue}{(ICML26)}}
& 9.4 & 9.4 & 16.7 & 11.8 \\

CoVer-VLA {\footnotesize \color{blue}{(ECCV26)}}
& 56.3 & \underline{18.8} & 34.4 & 36.5 \\

ReCAP  {\footnotesize \color{blue}{(NeurIPSW26)}}
& 10.4 & 8.3 & 10.4 & 9.7 \\

\rowcolor{cvprblue!10}
\ours (Ours)
& \textbf{97.9} & \textbf{40.6} & \textbf{51.0} & \textbf{63.2} \\

\bottomrule
\end{tabular}%
}

\end{table}

We further evaluate \ours on a UR10e robot under real-world conditions.
Post-training covers pick-and-place and hanging behaviors, and evaluation uses three held-out tasks:
\emph{PnPLemon} involves a new object, \emph{StackCube} requires precise placement on a small target, and \emph{PressStapler} requires a behavior not seen during post-training.

As shown in \cref{tab:realworld}, \ours achieves the highest success score on every task, exceeding the strongest baseline by 17.7 percentage points on average.
On \emph{PressStapler}, \ours scores highest, suggesting that demonstrations can provide behaviors not seen during post-training.
ReCAP scores below SFT, possibly because it uses retrieved joint positions, which are sensitive to real-world discrepancies between demonstrations and deployment.
These results support the effectiveness of our approach for adapting to held-out tasks, even under real-world variability.

\subsection{Demonstration Utilization Analyses}
\label{subsec:demonstration-usage}

\begin{figure}[t]
    \centering
    \includegraphics[width=\linewidth]{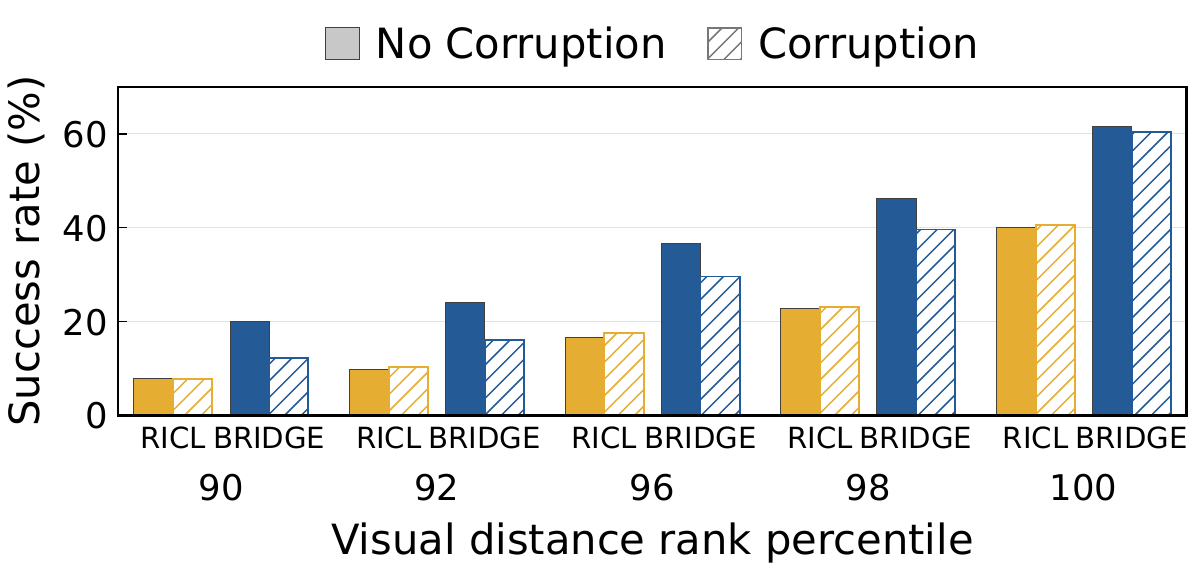}
    \caption{
    \textbf{Effect of less similar demonstrations.}
    Average success rates (\%) across four held-out LIBERO suites.
    We retrieve four demonstrations at percentile $p$ of the visual feature distance to the query ($p=100$ denotes top-4).
    Hatched bars (\emph{Corruption}) replace demonstration observations with query observations, but preserve the instructions and actions.
    }
    \label{fig:retrieval-rank}
\end{figure}

\begin{figure}[t]
    \centering
    \includegraphics[width=\columnwidth]{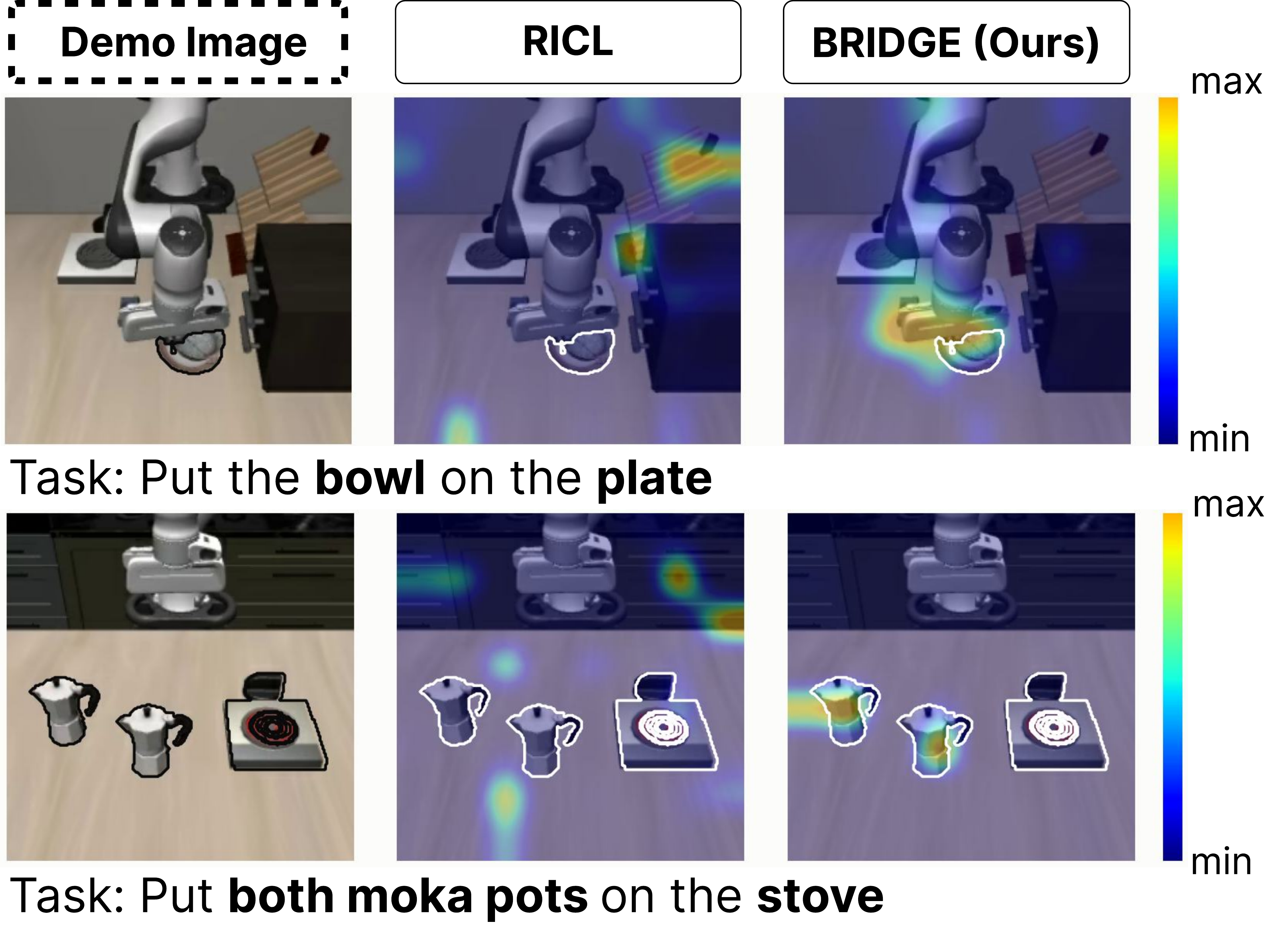}
    \caption{\textbf{Qualitative attention analysis on GR00T N1.7.}
    For each of two LIBERO tasks, we show a demonstration observation (left) and attention from the corresponding action tokens to image patches in RICL (middle) and \ours (right).
    Task-relevant objects are outlined with solid lines.}
    \label{fig:own_action_qualitative}
\end{figure}

We show that \ours uses multimodal information and input--action mappings in demonstrations to support task adaptation, through modality corruption~(\cref{tab:modality}, \cref{fig:retrieval-rank}), retrieval similarity~(\cref{fig:retrieval-rank}), and attention analyses~(\cref{fig:own_action_qualitative}).

\paragraph{\ours leverages information from all demonstration modalities.}

\begin{table}[t]
\centering
\caption{
\textbf{Effect of demonstration corruption.}
Average success rates (\%) across four held-out LIBERO suites.
Each demonstration modality is corrupted separately at test time while the query is unchanged.
\emph{No corruption} uses unmodified demonstrations (\textbf{bold}).
Gray numbers show the relative change (\%) from \emph{No corruption}.
}\label{tab:modality}

\setlength{\tabcolsep}{3pt}
\renewcommand{\arraystretch}{1.1}
\resizebox{\linewidth}{!}{%
\begin{tabular}{l@{\hspace{8pt}}c@{}lc@{}lc@{}l}
\toprule
Corruption type & RICL & & ReCAP & & \ours & \\
\midrule

No corruption
& \textbf{40.1} &
& \textbf{38.4} &
& \textbf{61.5} & \\

\midrule
\rowcolor{gray!15}
\multicolumn{7}{l}{\emph{Observations}} \\

\quad Black
& 40.1 & {\footnotesize\color{gray}($0.0$)}
& 39.1 & {\footnotesize\color{gray}($+1.8$)}
& 43.0 & {\footnotesize\color{gray}($-30.1$)} \\

\quad From diff. task
& 38.7 & {\footnotesize\color{gray}($-3.5$)}
& 40.5 & {\footnotesize\color{gray}($+5.5$)}
& 54.0 & {\footnotesize\color{gray}($-12.2$)} \\

\rowcolor{gray!15}
\multicolumn{7}{l}{\emph{Instructions}} \\

\quad Random tokens
& 42.2 & {\footnotesize\color{gray}($+5.2$)}
& 41.3 & {\footnotesize\color{gray}($+7.6$)}
& 48.8 & {\footnotesize\color{gray}($-20.7$)} \\

\quad From diff. task
& 40.7 & {\footnotesize\color{gray}($+1.5$)}
& 41.7 & {\footnotesize\color{gray}($+8.6$)}
& 59.9 & {\footnotesize\color{gray}($-2.6$)} \\

\rowcolor{gray!15}
\multicolumn{7}{l}{\emph{Actions}} \\

\quad Gaussian noise
& 29.3 & {\footnotesize\color{gray}($-26.9$)}
& 12.4 & {\footnotesize\color{gray}($-67.7$)}
& 48.0 & {\footnotesize\color{gray}($-22.0$)} \\

\quad From diff. task
& 0.2 & {\footnotesize\color{gray}($-99.5$)}
& 0.0 & {\footnotesize\color{gray}($-100$)}
& 0.8 & {\footnotesize\color{gray}($-98.7$)} \\

\bottomrule
\end{tabular}%
}
\end{table}

During VLA ICL, a policy should be able to use information from all demonstration modalities.
To examine this, we individually apply diverse corruptions to demonstration observations, instructions, and actions at test time to RICL, ReCAP, and \ours while leaving the query unchanged.
Following MLLM studies that corrupt each modality to measure its use~\cite{xu2025introspection,baldassini2024makes,chen2025can}, we replace observation images with black images, replace instructions with random tokens sampled from LIBERO-90 instructions, and add Gaussian noise ($\sigma=0.5$) to actions.
We also replace each modality with that from a different task to disrupt task-relevant information while retaining realistic content.

If the policy does not effectively utilize a demonstration modality, corrupting that modality should cause a negligible drop in success rate.
As shown in~\cref{tab:modality}, RICL and ReCAP do not exhibit substantial performance drops when demonstration observations or instructions are corrupted, whereas \ours exhibits larger drops, suggesting a greater contribution of these modalities.
However, even for \ours, replacing demonstration instructions with those from another task causes a relatively small performance drop, likely because the unchanged query instruction still specifies the target task. 
In contrast, all methods show substantial performance degradation when demonstration actions are corrupted.
These results suggest that baselines rely primarily on demonstration actions, whereas \ours leverages all demonstration modalities.

\paragraph{\ours remains effective with less similar demonstrations.}

We investigate whether \ours can effectively use demonstrations that are less similar to the query.
We test this by replacing the top-4 demonstrations with four at the $p$-th percentile of the $\ell_2$ visual feature-distance ranking.
As shown in~\cref{fig:retrieval-rank}, \ours outperforms RICL at every percentile, while both methods benefit from more similar demonstrations.
Notably, \ours at the 98th percentile even surpasses RICL at the 100th percentile, suggesting that effective demonstration utilization can partly compensate for lower similarity.

\paragraph{\ours captures input--action mappings within demonstrations.}
To further investigate whether \ours captures input--action mappings within demonstrations, we replace demonstration observations with query observations (\emph{Corruption}), keeping instructions and actions unchanged~(\cref{fig:retrieval-rank}).
Unlike replacing observations with those from a different task, this preserves the overall task and scene information while disrupting the mapping from each demonstration's observation and instruction to its action.
This reduces \ours's success rate across percentiles, suggesting that it uses input--action mappings within demonstrations.
In contrast, RICL shows little change, consistent with its limited use of demonstration observations in~\cref{tab:modality}.
We provide further analysis of input--action mappings in~\cref{appx:querypastesuppl}.

\paragraph{\ours attends to action-relevant regions within demonstrations.}

In \cref{fig:own_action_qualitative}, demonstration action tokens in \ours attend more to action-relevant regions of their own observations than those in RICL.
This suggests that \ours captures visual input--action mapping within demonstrations.
We provide additional qualitative analysis across VLA backbones in each of the four held-out LIBERO task suites in~\cref{fig:own_action_qualitative_full}.

\subsection{Additional Analyses}
\label{subsec:analysis}

\paragraph{Effect of retrieval pool size.}

\begin{figure}[t]
    \centering
    \includegraphics[width=\linewidth]{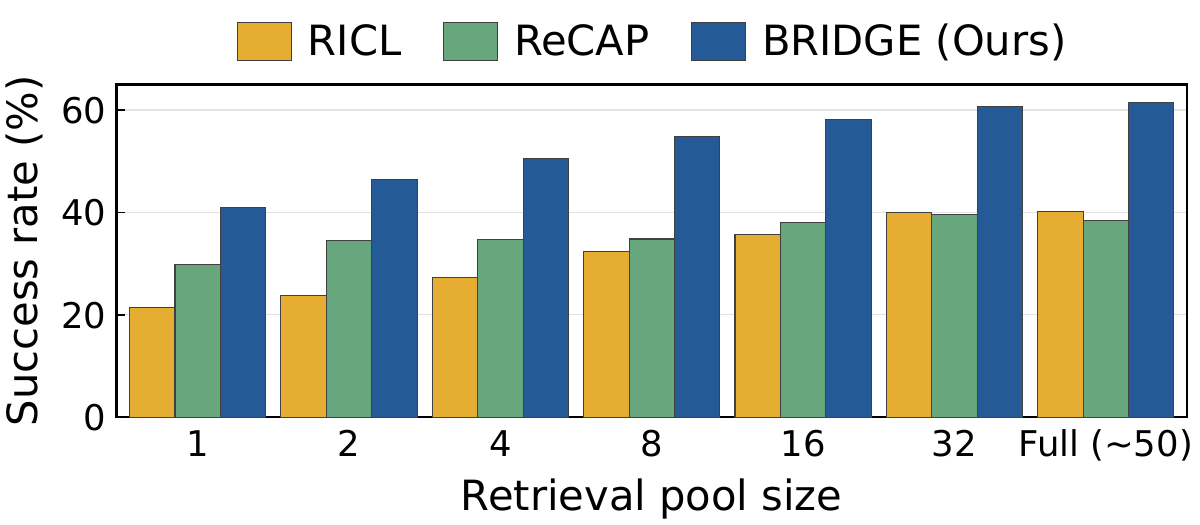}
    \caption{
    \textbf{Effect of retrieval pool size.}
    Average success rates (\%) across four held-out LIBERO suites.
    Pool size denotes the number of available demonstration trajectories per task.
    }
    \label{fig:poolsize}
\end{figure}

Collecting robot demonstrations can be costly~\cite{khazatsky2024droid,kang2026dart}, so robots may need to adapt to new tasks with only a few demonstrations.
We therefore evaluate performance with smaller retrieval pools by randomly sampling demonstrations for each task.
As shown in~\cref{fig:poolsize}, \ours achieves the highest success rate across all pool sizes.
\ours matches even the best full-pool baseline with only one demonstration trajectory as the pool (41.0\%) and continues to improve as the pool grows.
RICL struggles with smaller retrieval pools, suggesting that it requires more demonstrations for effective task adaptation.
Meanwhile, ReCAP shows only modest gains as the retrieval pool grows, suggesting that it benefits less from additional demonstrations.
We provide results with \piofive and with suite-wide pools that combine demonstrations from all tasks in each suite in~\cref{fig:poolsize_pi05,fig:poolsize_suite}.

\paragraph{Effect of post-training steps.}

\begin{figure}[t]
    \centering
    \includegraphics[width=\linewidth]{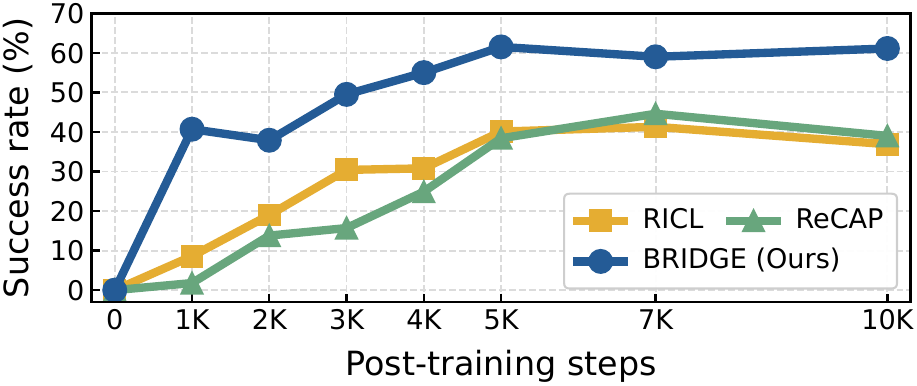}
    \caption{
    \textbf{Effect of post-training steps.}
    Average success rates (\%) across four held-out LIBERO suites.
    \ours at 1K steps nearly matches RICL and ReCAP at 5K steps.
    Extending training beyond 5K steps yields no substantial gains for any method.
    }
    \label{fig:post-training-steps}
\end{figure}

We evaluate methods across different post-training steps~(\cref{fig:post-training-steps}).
With only 1K steps, \ours achieves performance comparable to baselines trained for 5K steps.
Extending baseline training beyond 5K steps does not close the gap with \ours.

\subsection{Component Analyses}
\label{subsec:ablation}

\paragraph{Ablation studies of \ours.}

\begin{table}[t]
    \centering
    \footnotesize
    \caption{
    \textbf{Ablation of \ours.}
    Average success rates (\%) across four held-out LIBERO suites.
    Consistent improvements across backbones validate the effectiveness of our proposed components.
    }
    \label{tab:ablation}

    \resizebox{0.8\linewidth}{!}{%
    \begin{tabular}{cccc}
    \toprule
    \multicolumn{2}{c}{Components} & \multicolumn{2}{c}{VLA Policy} \\
    \cmidrule(lr){1-2} \cmidrule(lr){3-4}
    \compone & \comptwo & GR00T N1.7 & \piofive \\
    \midrule
    \xmark & \xmark & 43.1 & 26.8 \\
    \cmark & \xmark & 46.3 & 32.9 \\
    \xmark & \cmark & 57.7 & 33.6 \\
    \rowcolor{cvprblue!10}
    \cmark & \cmark & \textbf{61.5} & \textbf{35.0} \\
    \bottomrule
    \end{tabular}%
    }
\end{table}

\Cref{tab:ablation} shows that each component improves performance, with or without the other, on two different backbones.
Combining the two components achieves the best performance on both backbones.

\paragraph{What makes \compone effective?}
We investigate whether \compone's gains come from its dedicated cross-attention pathway and gradient detachment.
First, to assess the need for a dedicated cross-attention pathway, we remove \compone and either increase the backbone's LoRA rank (\emph{Matched LoRA}) or amplify the backbone's existing self-attention from demonstration action tokens to their observation and instruction tokens (\emph{Enhanced SA}).
Second, to assess gradient detachment, we retain the cross-attention pathway but either remove its adapter and let its gradients update the reused backbone projections (\emph{Shared attention}) or allow its gradients to update the backbone (\emph{w/o grad. detach}).

\begin{figure}[t]
    \centering
    \includegraphics[width=\linewidth]{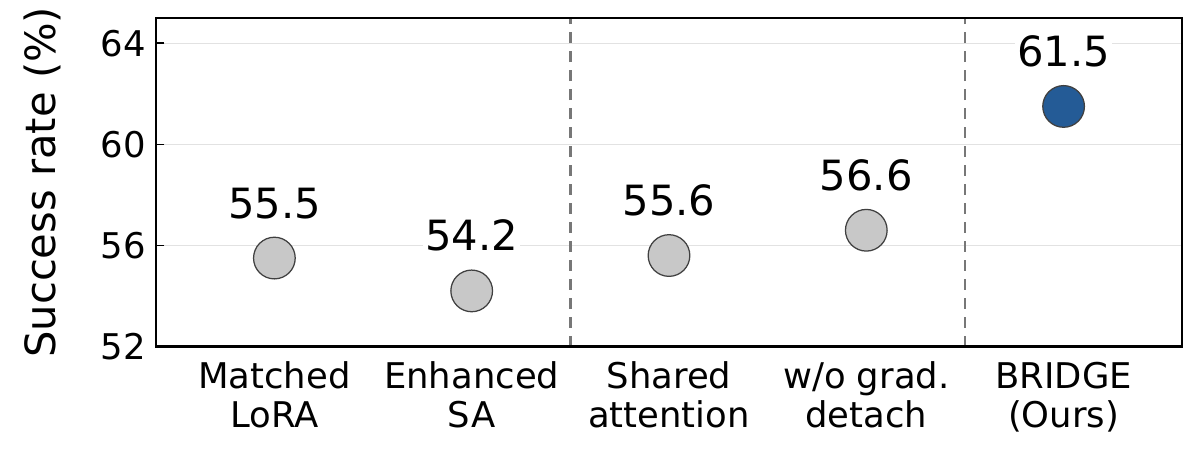}
    \caption{\textbf{Design choices for \compone.}
    Average success rates (\%) across four held-out LIBERO suites.
    We compare \compone with four alternatives within \ours.}
    \label{fig:compone-design-choice}
\end{figure}

As shown in~\cref{fig:compone-design-choice}, all alternatives underperform \compone.
Neither additional parameters nor enhanced self-attention matches its performance, supporting the benefit of a dedicated cross-attention pathway.
Furthermore, removing the adapter or allowing gradients to flow into the backbone reduces performance, suggesting that independent adaptation also contributes to its effectiveness.

\begin{figure}[t]
    \centering
    \includegraphics[width=\linewidth]{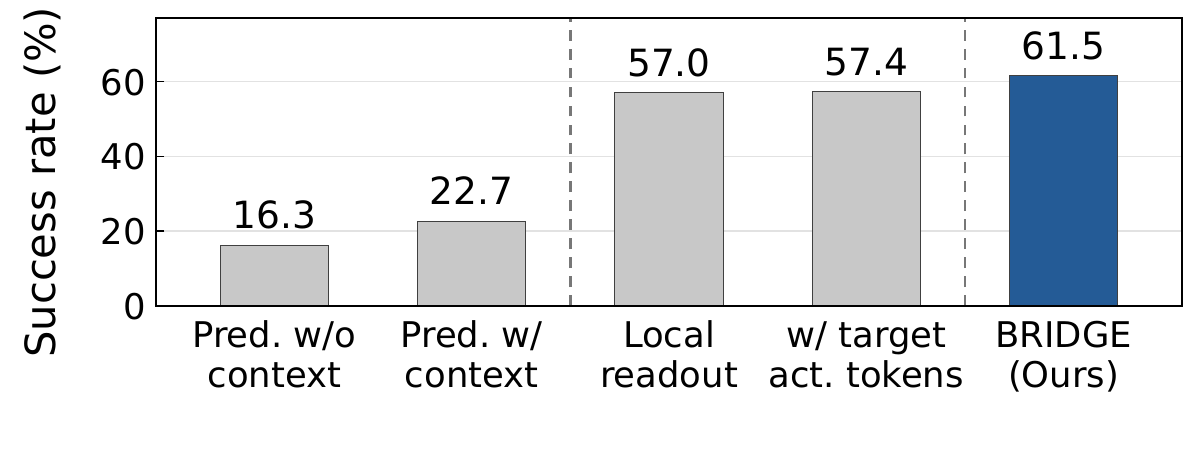}
    \caption{\textbf{Design choices for \comptwo.}
    Average success rates (\%) across four held-out LIBERO suites.
    We compare \comptwo with four alternatives within \ours.
    }
    \label{fig:comptwo-design-choice}
\end{figure}

\paragraph{What makes \comptwo effective?}
We investigate whether \comptwo's gains come from reconstructing demonstration actions through full-context representations and its choice of reconstruction readout.
First, to assess the role of full-context reconstruction, we strictly mask attention to prevent each target demonstration action from influencing the preceding features used to predict it.
Instead of full-context attention, \emph{Pred. w/o context} lets the head attend only to each demonstration’s own observation and instruction, while \emph{Pred. w/ context} lets it attend to all preceding features.
Both underperform even \ours without \comptwo (46.3\%; \cref{tab:ablation}), highlighting the importance of full-context attention for effective demonstration action reconstruction.

Second, to assess the reconstruction readout, we retain full-context attention but restrict the readout to the target demonstration's observation and instruction (\emph{Local readout}) or include target action tokens with preceding features (\emph{w/ target act. tokens}).
As shown in~\cref{fig:comptwo-design-choice}, both variants underperform \comptwo.
The former suggests the benefit of using broader context features, while the latter shows that reading the target action tokens directly lowers performance.
Together, these results support reconstructing demonstration actions from contextualized features preceding their action tokens, consistent with the readout used for query-action prediction.
We provide additional results on different design choices for \comptwo in~\cref{appx:coeff-sweep,appx:dare-information,appx:dare-head}.

\section{Conclusion}
\label{sec:conclusion}
We propose \ours, a post-training recipe for VLA ICL.
Our method combines \compone, which binds demonstration actions to their inputs, and \comptwo, which shapes demonstration representations for query-action prediction, thus helping policies use multimodal information from demonstrations.
Across VLA backbones and benchmarks, \ours improves adaptation to held-out tasks with ICL.

\section{LLM Usage Statement}
\label{sec:llm_usage}
We use Codex and Claude for language editing, including sentence refinement and grammatical corrections.
We also use Codex and Claude Code to assist with the implementation of experiments.

{
    \small
    \bibliographystyle{ieeenat_fullname}
    \bibliography{main}
}

\newpage
\appendix
This supplementary material provides implementation details, experimental protocols, and additional results for \ours.
It is organized as follows, with the corresponding parts of the main paper given in parentheses.

\paragraph{Method Details.}
\begin{itemize}
    \item \textbf{\Cref{appx:pseudocode}} Pseudocode of \ours~(\cref{sec:approach}).
    \item \textbf{\Cref{appx:ours}} Post-Training Configuration~(\cref{subsec:setup}).
    \item \textbf{\Cref{appx:demobind}} Details of \compone~(\cref{subsec:comp1}).
    \item \textbf{\Cref{appx:dare}} Details of \comptwo~(\cref{subsec:comp2}).
    \item \textbf{\Cref{appx:implementation_details}} Implementation Details~(\cref{subsec:setup}).
\end{itemize}

\paragraph{Baseline Details.}
\begin{itemize}
    \item \textbf{\Cref{appx:MLLM_baselines}} MLLM In-Context Learning Baselines~(\cref{tab:main}).
    \item \textbf{\Cref{appx:vla_baselines}} VLA Test-Time Adaptation Baselines~(\cref{subsec:setup,tab:main,tab:robotwin,tab:pi05,tab:realworld}).
\end{itemize}

\paragraph{Experimental Setup.}
\begin{itemize}
    \item \textbf{\Cref{appx:hyperparam}} Training Configurations and Hyperparameters~(\cref{subsec:setup}).
    \item \textbf{\Cref{appx:libero_setup}} LIBERO~(\cref{subsec:setup}).
    \item \textbf{\Cref{appx:robotwin_setup}} RoboTwin 2.0~(\cref{subsec:setup}).
    \item \textbf{\Cref{appx:realworld_setup}} Real-World Experiments~(\cref{subsec:setup,subsec:realworld_results}).
    \item \textbf{\Cref{appx:evaluation_scope}} Evaluation Scope~(\cref{subsec:training_evaluation}).
\end{itemize}

\paragraph{Simulation and Real-World Results (\cref{subsec:simulation_results,subsec:realworld_results}).}
\begin{itemize}
    \item \textbf{\Cref{appx:detailed_results}} Simulation Benchmarks~(\cref{tab:main,tab:robotwin,tab:pi05}).
    \item \textbf{\Cref{appx:realworld_detail}} Real-World Experiments~(\cref{tab:realworld}).
    \item \textbf{\Cref{appx:training_seeds}} Robustness Across Training Seeds.
\end{itemize}

\paragraph{Demonstration Utilization Analyses (\cref{subsec:demonstration-usage}).}
\begin{itemize}
    \item \textbf{\Cref{appx:detailed_results_corruption}} Detailed Demonstration Corruption Results~(\cref{tab:modality}).
    \item \textbf{\Cref{appx:language-instruction}} Use of Demonstration Instructions~(\cref{subsec:demonstration-usage}).
    \item \textbf{\Cref{appx:similarity}} Effect of Demonstration Similarity~(\cref{fig:retrieval-rank}).
    \item \textbf{\Cref{appx:querypastesuppl}} Observation--Action Mappings within Demonstrations~(\cref{fig:retrieval-rank}).
    \item \textbf{\Cref{appx:attention_analysis}} Attention to Demonstration Observations~(\cref{fig:own_action_qualitative}).
\end{itemize}

\paragraph{Additional Analyses (\cref{subsec:analysis}).}
\begin{itemize}
    \item \textbf{\Cref{appx:poolsize}} Effect of Retrieval Pool Size~(\cref{fig:poolsize}).
    \item \textbf{\Cref{appx:n-shot}} Effect of the Number of Demonstrations Given as Context.
    \item \textbf{\Cref{appx:retriever}} Effect of the Demonstration Retriever.
    \item \textbf{\Cref{appx:diff-scene}} Robustness to Query Scene Perturbations.
    \item \textbf{\Cref{supp:layer_selection}} Computational Cost and Efficient Post-Training~(\cref{fig:post-training-steps}).
\end{itemize}

\paragraph{Additional Component Analyses (\cref{subsec:ablation}).}
\begin{itemize}
    \item \textbf{\Cref{appx:ablation_detail}} Ablation with Standard Deviations~(\cref{tab:ablation}).
    \item \textbf{\Cref{appx:compone-design-choice-implementation}} Implementation of \compone Variants~(\cref{fig:compone-design-choice}).
    \item \textbf{\Cref{appx:comptwo-design-choice-implementation}} Implementation of \comptwo Variants~(\cref{fig:comptwo-design-choice}).
    \item \textbf{\Cref{appx:coeff-sweep}} Weighting Coefficient Sweep~(\cref{subsec:setup}).
    \item \textbf{\Cref{appx:dare-information}} Where \comptwo Places Information from Demonstration Action Tokens~(\cref{subsec:ablation}).
    \item \textbf{\Cref{appx:dare-head}} Contributions of the Shared Action Head and Representations~(\cref{subsec:ablation}).
\end{itemize}

\section{Method Details}
\label{sec:method_details}

We provide additional details on the architecture and post-training procedure of \ours.

\subsection{Pseudocode of \ours}
\label{appx:pseudocode}

\begin{algorithm}[t]
\caption{Post-training of \ours with GR00T N1.7.}
\label{alg:post-train}
\small
\begin{algorithmic}[1]
\Require Pretrained VLA policy $\pi_{\theta_0}$; training data $\mathcal{T}$; demonstration pool $\mathcal{P}$; context size $N$;
training steps $S$; weighting coefficient $\lambda$
\item[\textbf{Notation:}]
$\mathcal{D}=(d_1,\ldots,d_N)$, where $d_i=(o_i,l_i,a_i)$.
$\operatorname{sg}$ denotes stop-gradient.

\Statex
\Function{PostTrain}{$\mathcal{T},\mathcal{P}$}
    \State Initialize \ours from $\pi_{\theta_0}$ with trainable parameters $\phi$
    \For{$s=1,\ldots,S$}
        \State Fetch the next query $(o_q,l_q,a_q)$ from $\mathcal{T}$
        \State $\mathcal{D} \gets \Call{Retrieve}{o_q,\mathcal{P},N}$
        \State $\mathbf{h} \gets \Call{Encode}{\mathcal{D},o_q,l_q}$
        \Statex \hspace*{\dimexpr\algorithmicindent*2\relax}
            \textcolor{cvprblue}{\texttt{//} \comptwo starts}
        \State $\mathbf{C}_q \gets
            \operatorname{VL\text{-}SelfAttn}(\operatorname{LN}(\mathbf{h}))$
        \State $\mathcal{L}_{\mathrm{q}} \gets
            \mathcal{L}_{\pi_\theta}(a_q;\mathbf{C}_q)$
        \For{$i=1,\ldots,N$}
            \State $\mathbf{C}_i \gets$ features in $\mathbf{C}_q$ preceding $a_i$
            \State $\mathcal{L}_{\mathrm{r}}^i \gets
                \mathcal{L}_{\pi_\theta}(a_i;\mathbf{C}_i)$
        \EndFor
        \State $\mathcal{L} \gets \mathcal{L}_{\mathrm{q}} +
            \frac{\lambda}{N}\sum_{i=1}^{N}\mathcal{L}_{\mathrm{r}}^i$
        \Statex \hspace*{\dimexpr\algorithmicindent*2\relax}
            \textcolor{cvprblue}{\texttt{//} \comptwo ends}
        \State $\phi \gets \Call{OptimizerStep}{\phi,\nabla_{\phi}\mathcal{L}}$
    \EndFor
    \State \Return $\phi$
\EndFunction

\Statex
\Function{Encode}{$\mathcal{D},o_q,l_q$}
    \State $\mathbf{h}^{0} \gets \Call{Embed}{\mathcal{D},o_q,l_q}$
    \For{$k=1,\ldots,L$}
        \State $\mathbf{h}^{k} \gets
            \operatorname{VLBackboneLayer}_k(\mathbf{h}^{k-1})$
        \Statex \hspace*{\dimexpr\algorithmicindent*2\relax}
            \textcolor{cvprblue}{\texttt{//} \compone starts}
        \For{$i=1,\ldots,N$}
            \State $Q \gets \operatorname{sg}(\mathbf{h}_i^{a,k})$
            \State $K/V \gets
                \operatorname{sg}([\mathbf{h}_i^{o,k};\mathbf{h}_i^{l,k}])$
            \State $\mathbf{b}_i^k \gets \operatorname{CrossAttn}_k(Q,K/V)$
            \State $\mathbf{h}_i^{a,k} \gets
                \mathbf{h}_i^{a,k} + \gamma_k \operatorname{LN}(\mathbf{b}_i^k)$
        \EndFor
        \Statex \hspace*{\dimexpr\algorithmicindent*2\relax}
            \textcolor{cvprblue}{\texttt{//} \compone ends}
    \EndFor
    \State \Return $\mathbf{h}^{L}$
\EndFunction
\end{algorithmic}
\end{algorithm}

\Cref{alg:post-train} summarizes the post-training procedure of \ours.

\subsection{Post-Training Configuration}
\label{appx:ours}

We initialize each policy from its pretrained checkpoint and post-train it with \compone and \comptwo.
We apply LoRA~\cite{hu2022lora} adapters to all linear layers of the vision--language backbone, use separate LoRA adapters for \compone, and fully fine-tune the action head.
We do not use the action interpolation employed by RICL~\cite{sridhar2025ricl}.
We do not provide the proprioceptive states of demonstrations (\eg, absolute joint positions) as context, and the action head uses only the query's proprioceptive state during inference.
For \comptwo, the action head uses each demonstration's own state when reconstructing its action.

\begin{figure}[t]
    \centering
    \includegraphics[width=\linewidth]{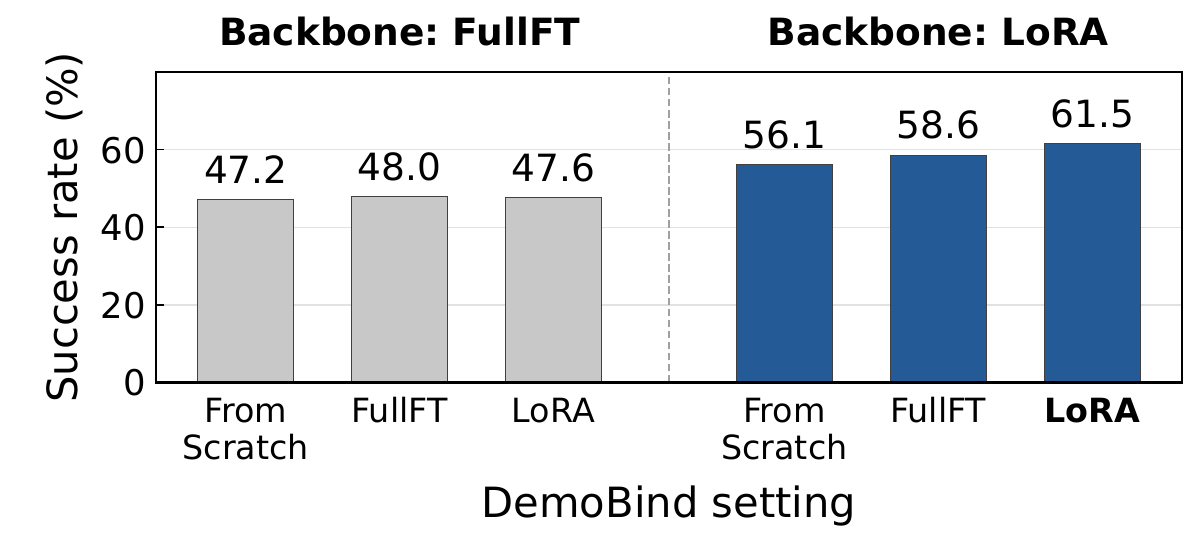}
    \caption{
    \textbf{Post-training design choice.}
    Average success rates (\%) on LIBERO.
    Colors indicate backbone update strategies, and x-axis labels indicate \compone settings.
    \emph{FromScratch} trains projections from scratch, while \emph{FullFT} and \emph{LoRA} adapt pretrained projections.
    }
    \label{fig:lora-design-choice}
\end{figure}

We compare six post-training configurations by combining two post-training strategies for the vision--language backbone with three \compone settings, detailed in~\cref{tab:post-training-config}.
As shown in~\cref{fig:lora-design-choice}, applying LoRA to both achieves the highest success rate.
Adapting the backbone with LoRA outperforms FullFT across all \compone settings.

\subsection{Details of \compone}
\label{appx:demobind}

For each of the query, key, value, and output projections at layer $k$, \compone reuses the corresponding backbone projection and adds a separate LoRA update~\cite{hu2022lora}:
\begin{equation}
W^{\mathrm{DB}}_k = \operatorname{sg}\!\left(W_k + \Delta W^{\mathrm{b}}_k\right) + \Delta W^{\mathrm{DB}}_k,
\label{eq:demobind-proj}
\end{equation}
where $W_k$ is the pretrained weight, $\Delta W^{\mathrm{b}}_k$ is the vision--language backbone LoRA update, $\Delta W^{\mathrm{DB}}_k$ is the \compone LoRA update, and $\operatorname{sg}(\cdot)$ denotes stop-gradient.
The hidden states entering \compone are detached only within the \compone branch, so gradients through the skip connection that bypasses \compone's cross-attention are preserved.

The \compone LoRA uses rank $r=8$ and scaling parameter $\alpha=8$.
Each LoRA down-projection uses Kaiming uniform initialization~\cite{he2015kaiminginit} and its up-projection is initialized to zero, following the default LoRA initialization.
The attention head configuration matches that of the corresponding backbone layer.
Each layer has its own LoRA parameters and residual gate, shared across all demonstrations.
The residual gate $\gamma_k$ is parameterized as
\begin{equation}
    \gamma_k = \tanh(g_k),
\end{equation}
where $g_k$ is a learnable scalar initialized to zero.
The added residual is therefore zero at initialization~\cite{alayrac2022flamingo,zhang2024llamaadapter}.

\begin{table}[t]
\centering
\caption{
\textbf{Backbone and \compone update settings.}
Each backbone setting is combined with each \compone setting.
}
\label{tab:post-training-config}
\small
\setlength{\tabcolsep}{4pt}
\renewcommand{\arraystretch}{1.1}
\begin{tabularx}{\linewidth}{@{}llX@{}}
\toprule
Module & Setting & Description \\
\midrule
Backbone
& \emph{LoRA}
& Low-rank updates to all linear layers. \\
& \emph{FullFT}
& Full fine-tuning of all backbone parameters. \\
\midrule
\compone
& \emph{LoRA}
& Separate low-rank updates to reused backbone attention projections. \\
& \emph{FullFT}
& Full fine-tuning of projections initialized from the pretrained backbone. \\
& \emph{FromScratch}
& Training randomly initialized projections. \\
\bottomrule
\end{tabularx}
\end{table}

\subsection{Details of \comptwo}
\label{appx:dare}

We use each policy's original flow-matching loss~\cite{bjorck2025gr00t,intelligence2025pi05,lipman2023flowmatching} for both query-action prediction and demonstration action reconstruction.
Noise and time are sampled independently for each target.
We set $\lambda=4.0$ in \cref{eq:final-loss} and average the loss over action steps and dimensions across all targets.

For demonstration reconstruction, the action head reads only the selected prefix features.
Although the target action-token positions are excluded, the selected features can retain target-action information incorporated through full-context attention.
Thus, \comptwo does not require inferring $a_i$ from $o_i$ and $l_i$ alone; it transfers $a_i$, available through attention, into the preceding features in a form that the shared action head can use.
All targets share one vision--language backbone forward pass and the same action head.

\subsection{Implementation Details}
\label{appx:implementation_details}

\paragraph{GR00T N1.7.}
GR00T N1.7~\cite{bjorck2025gr00t} uses 16 layers of its language model with causal attention, and we apply \compone after each layer.
The last-layer outputs then pass through vision--language self-attention layers, which serve as the full-context attention in \comptwo.
For \comptwo, we reuse the resulting features across targets and apply each target's prefix readout mask in the action head's cross-attention.
The mask restricts direct readout without removing information already propagated through self-attention.

\paragraph{\piofive.}
\piofive~\cite{intelligence2025pi05} encodes the full in-context sequence with bidirectional prefix attention, which serves as the full-context attention in \comptwo at every layer.
We apply \compone at every layer of the language model and cache the keys and values at each layer.
For \comptwo, the action expert reuses this cache across targets with target-specific prefix readout masks applied at every layer.
Thus, the conditioning features correspond to layer-wise keys and values rather than only the final-layer backbone outputs.

\section{Baseline Details}
\label{sec:baseline_details}

In this section, we describe the details of (i) MLLM in-context learning baselines~(\cref{appx:MLLM_baselines}) and (ii) VLA test-time adaptation baselines~(\cref{appx:vla_baselines}).
Unless otherwise specified, we retain the original components of each baseline and its underlying VLA policy.

\subsection{MLLM In-Context Learning Baselines}
\label{appx:MLLM_baselines}

\paragraph{DARA.}
DARA~\cite{chen2025dara} observes that MLLMs tend to rely on textual information while underutilizing visual information in ICL demonstrations.
To address this, it introduces learnable scaling parameters that amplify the contribution of visual tokens by adjusting their attention norms.
Moreover, its attention-based scaling mechanism is designed for MLLMs, making direct application to VLA policies nontrivial, as these policies must integrate visual observations with action representations for action prediction.
We adapt the authors' official code\footnote{\url{https://github.com/chenxshuo/true-micl}} to our setup.

\paragraph{MimIC.}
MimIC~\cite{jiang2025mimic} trains lightweight modules to reproduce the effect of in-context demonstrations on the query.
It inserts learned shift vectors after attention layers, one per attention head, rather than after feed-forward layers as in prior shift-vector methods.
At inference, these learned shifts are applied directly to queries without requiring demonstrations.
To maximize MimIC's performance for comparison, we include $N$-shot demonstrations during not just training but also inference.
However, MimIC is primarily designed to approximate demonstration effects in MLLMs, rather than explicitly conditioning predictions on demonstrations.
This makes its application to VLA policies challenging, where demonstration observations and actions must be jointly leveraged to predict actions for held-out tasks.
We adapt the authors' official code\footnote{\url{https://github.com/Kamichanw/MimIC}} to our setup.

\paragraph{Transferability of MLLM ICL methods to VLA policies.}

\begin{table}[t]
    \centering
    \caption{
    \textbf{MLLM and VLA in-context learning across different numbers of demonstrations.}
    We report average accuracy (\%) on four held-out TrueMICL datasets for the MLLM and average success rates (\%) across four held-out LIBERO suites for the VLA policy, with mean and sample standard deviation across three evaluation seeds.
    Best and second-best means within each evaluation setting are
    \textbf{bold} and \underline{underlined}, respectively.
    }
    \label{tab:MLLM_icl_validation}
    \resizebox{\columnwidth}{!}{%
    \begin{tabular}{lccccc}
    \toprule
    Method & 0-shot & 1-shot & 2-shot & 4-shot & Avg. \\
    \midrule

    \multicolumn{6}{l}{\textit{MLLM: Cosmos-Reason2-2B}} \\
    \midrule

    Off-the-Shelf
    & 16.6\std{0.9}
    & 32.2\std{0.6}
    & 28.1\std{0.5}
    & 31.7\std{0.1}
    & 27.2\std{0.3} \\

    MimIC {\footnotesize \color{blue}{(CVPR25)}}
    & \textbf{27.9\std{0.9}}
    & \textbf{42.8\std{4.3}}
    & \textbf{38.7\std{0.7}}
    & \textbf{39.8\std{1.2}}
    & \textbf{37.3\std{1.6}} \\

    DARA {\footnotesize \color{blue}{(COLM25)}}
    & \underline{18.2\std{0.8}}
    & \underline{32.4\std{1.1}}
    & \underline{32.9\std{1.1}}
    & 29.1\std{1.2}
    & 28.2\std{0.7} \\

    \rowcolor{cvprblue!10}
    \ours (Ours)
    & 18.0\std{0.2}
    & 31.2\std{0.2}
    & 31.0\std{0.2}
    & \underline{34.7\std{0.0}}
    & \underline{28.7\std{0.2}} \\

    \midrule
    \multicolumn{6}{l}{\textit{VLA: GR00T N1.7}} \\
    \midrule

    SFT (Post-Train Set)
    & \textbf{17.6\std{0.4}}
    & 0.0\std{0.0}
    & 0.0\std{0.0}
    & 0.0\std{0.0}
    & 4.4\std{0.1} \\

    MimIC {\footnotesize \color{blue}{(CVPR25)}}
    & 0.0\std{0.0}
    & 2.1\std{0.6}
    & 2.4\std{0.8}
    & 4.3\std{0.4}
    & 2.2\std{0.3} \\

    DARA {\footnotesize \color{blue}{(COLM25)}}
    & \underline{0.2\std{0.1}}
    & \underline{23.5\std{0.7}}
    & \underline{27.8\std{1.1}}
    & \underline{28.3\std{0.9}}
    & \underline{20.0\std{0.4}} \\

    \rowcolor{cvprblue!10}
    \ours (Ours)
    & 0.0\std{0.0}
    & \textbf{43.2\std{0.6}}
    & \textbf{52.1\std{1.0}}
    & \textbf{61.5\std{0.2}}
    & \textbf{39.2\std{0.4}} \\

    \bottomrule
    \end{tabular}%
    }
\end{table}

To verify the effectiveness of existing MLLM ICL methods before adapting them to VLA policies, we first evaluate MimIC and DARA on TrueMICL~\cite{chen2025dara} using Cosmos-Reason2-2B\footnote{\url{https://huggingface.co/nvidia/Cosmos-Reason2-2B}}, the vision--language backbone of GR00T N1.7.
Among the seven datasets in TrueMICL, we use Classification, Palindrome, and Sudoku for training, and the remaining four datasets (Operator Induction, Clock, Outlier, and CLEVR) for evaluation.
As shown in~\cref{tab:MLLM_icl_validation}, MimIC and DARA improve average accuracy over the off-the-shelf model, confirming their effectiveness in the MLLM setting.

We then apply the same implementations to GR00T N1.7, training on LIBERO-90 and evaluating on four LIBERO suites.
Despite their improvements in the MLLM setting using the same vision--language backbone, these methods show limited effectiveness in VLA ICL.
With four demonstrations, as in~\cref{tab:main}, MimIC achieves only 4.3\%, far below SFT on the post-training set (17.6\%), while DARA achieves 28.3\%, still well below VLA ICL methods such as RICL (40.1\%) and \ours (61.5\%).
Conversely, applied to the same MLLM, \ours improves average accuracy over the off-the-shelf model but remains below MimIC.
Its components are designed around demonstration action tokens and the action head of VLA policies, which we replace with answer tokens and the language-model head.
We also omit full-context attention, which disrupts the pretrained representations in the causal decoders of MLLMs~\citep{behnamghader2024llm2vec}.
In contrast, \ours achieves the highest success rate on the VLA policy with one or more demonstrations.
These results suggest that improvements in MLLM ICL do not necessarily translate to VLA policies, highlighting the limitations of directly transferring existing MLLM ICL methods and motivating the need for VLA-specific ICL approaches.

\subsection{VLA Test-Time Adaptation Baselines}
\label{appx:vla_baselines}

\paragraph{RICL.}
RICL~\cite{sridhar2025ricl} post-trains the VLA policy conditioned on the retrieved demonstrations $\mathcal{D}$ and fuses its output with the action chunk $a_1$ of the nearest demonstration $d_1$ through a distance-weighted interpolation:
\begin{equation}
\label{eq:ricl-equation}
    \hat{a}_q = w(\delta)\, a_1 + \bigl(1 - w(\delta)\bigr)\, \pi_\theta(\mathcal{D}, o_q, l_q),
\end{equation}
where $\delta = \lVert R(o_q) - R(o_1) \rVert_2$ is the distance between the query and the nearest demonstration in the DINOv2 embedding space $R(\cdot)$~\cite{oquab2023dinov2}.
The weight $w(\delta)$ is defined as
\begin{equation}
    w(\delta) = \exp\!\left(-\lambda_w \frac{\min(\delta, \delta_{\max})}{\delta_{\max}}\right),
\end{equation}
where $\delta_{\max}$ is the maximum of $\delta$ over the post-training set.
Since $\delta$ is recomputed at every inference step, the weight adapts dynamically: the retrieved action dominates when a closely matching demonstration is found, whereas the policy's prediction dominates otherwise.
We set $\lambda_w=1.0$ for LIBERO and $\lambda_w=1.2$ for RoboTwin 2.0, so that the average of $w(\delta)$ over the post-training set is 0.5.
For real-world experiments, we use $\lambda_w=3.0$.

Since RICL was originally developed for autoregressive policies, we adapt the authors' implementation\footnote{\url{https://github.com/ricl-vla/ricl_openpi}} to flow-matching VLA policies following RA-VLA~\cite{jang2026ravla}.
Following the original RICL setup, we fine-tune only the language backbone while freezing the visual encoder.
We also evaluate adapting the vision--language backbone with LoRA ($r=8,\alpha=16$, as in \ours).
This variant achieves an average success rate of 36.2\% on LIBERO with GR00T N1.7, below the 40.1\% obtained with the original setup.
For action perturbation experiments, we corrupt the demonstration actions in both the policy input and the retrieved action chunk used for interpolation.

\paragraph{ReCAP.}
ReCAP~\cite{park2026recap} adapts a VLA policy to held-out tasks at test time by retrieving state--action chunks from a pool collected with a different embodiment and predicting a residual on top of the retrieved actions.
It is trained on paired target--pool demonstrations.
As our setup has a single embodiment, we retrieve from other episodes of the same task during training and from demonstrations of the held-out tasks at test time.
We adapt the official implementation\footnote{\raggedright\url{https://github.com/jeongeun980906/ReCAP-Cosmos-Policy}} to our backbones and extend it to four retrieved demonstrations, using a weighted $\ell_2$ distance over the robot state.
We train it on our post-training set with the original residual objective.

\paragraph{RA-VLA.}
RA-VLA~\cite{jang2026ravla} retrieves demonstrations using a learnable retriever trained with dynamic time warping supervision and conditions the action head on their visual and action features.
We obtained the authors' GR00T N1.5 implementation upon request and adapted it to GR00T N1.7 and \piofive.
We train the retriever and action head on our post-training set using the original objectives and hyperparameters while keeping the vision--language backbone frozen.

\paragraph{CoVer-VLA.}
CoVer-VLA~\cite{kwok2026covervla} generates $R_\text{inst}$ instruction rephrasings, samples $A_\text{cand}$ candidate action chunks per instruction, and selects an action using a SigLIP2~\cite{tschannen2025siglip2}-based verifier.
We adapt the official implementation\footnote{\url{https://github.com/cover-vla/cover-vla}} to our setup.
We train three verifiers on our post-training set using actions sampled from the SFT checkpoint, with a global batch size of $16{,}384$ across two NVIDIA B200 GPUs.
We paraphrase the task instructions using GPT-6.1 Sol with low reasoning effort and a prompt provided by the authors.
At inference, we aggregate the three verifiers' outputs following the original paper's default procedure.
\begin{table}[t]
    \centering
    \caption{\textbf{Effect of verifier training data on CoVer-VLA with GR00T N1.7.}
    \emph{Post-Train} denotes the post-training set, and \emph{Eval} denotes the evaluation set.}
    \label{tab:cover-vla-details}
    \resizebox{\linewidth}{!}{%
    \begin{tabular}{lccccc}
        \toprule
        Verifier Training Set & Spatial & Object & Goal & Long & Avg. \\
        \midrule
        LIBERO-90 (Post-Train) & 30.7 & 13.9 & 13.6 & 5.0 & 15.8 \\
        LIBERO-4Suites (Eval) & 28.0 & 17.0 & 21.4 & 3.2 & 17.4 \\
        \bottomrule
    \end{tabular}%
    }
\end{table}
Training the verifier on either the post-training or evaluation set yields similarly limited performance~(\cref{tab:cover-vla-details}).

\section{Experimental Setup}
\label{sec:experimental_setup_supp}

\begin{figure*}
    \centering
    \includegraphics[width=\linewidth]{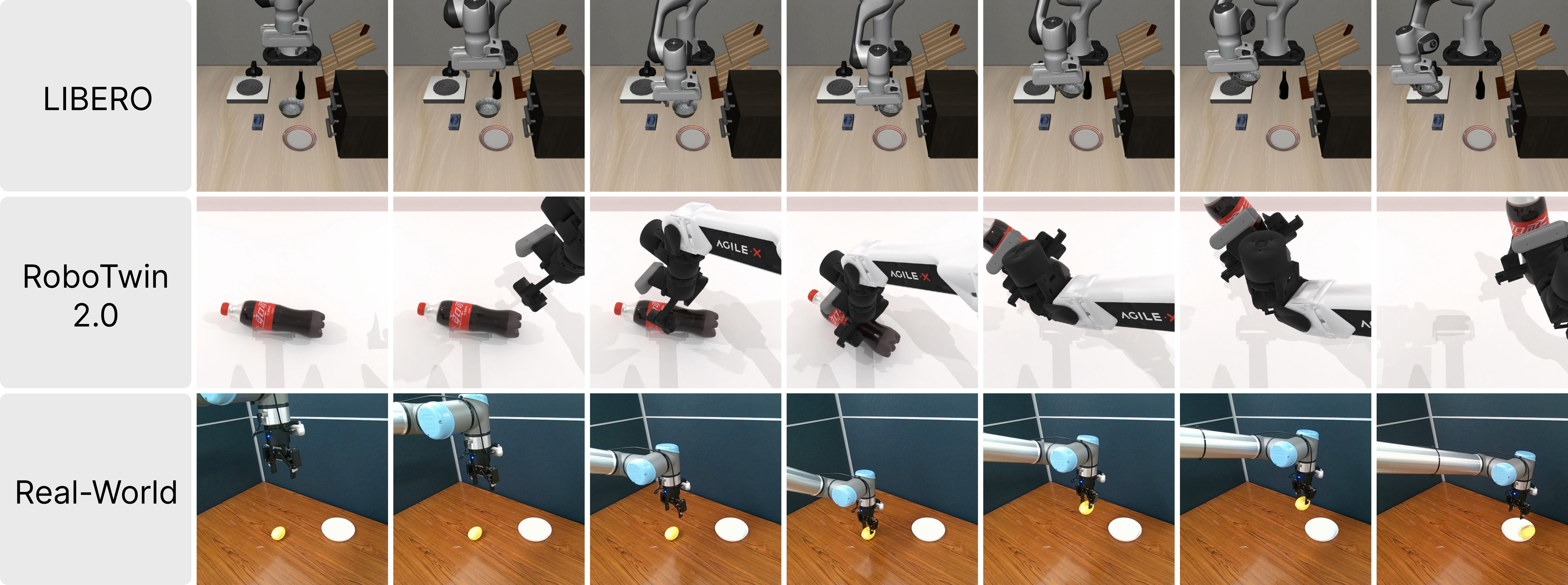}
    \caption{
    \textbf{Overview of experimental setups.}
    Representative task rollouts in LIBERO (top), RoboTwin 2.0 (middle), and our real-world UR10e setup (bottom).
    Frames are ordered chronologically from left to right.
    }
    \label{fig:experiment-setup}
\end{figure*}

We provide detailed training configurations~(\cref{appx:hyperparam}), the LIBERO~\cite{liu2023libero} setup~(\cref{appx:libero_setup}), the RoboTwin 2.0~\cite{chen2026robotwin} setup~(\cref{appx:robotwin_setup}), and the real-world setup~(\cref{appx:realworld_setup}).
Furthermore, we define the evaluation scope for each setup~(\cref{appx:evaluation_scope}).
\Cref{fig:experiment-setup} shows representative rollouts from each experimental setup.

\subsection{Training Configurations and Hyperparameters}
\label{appx:hyperparam}

\paragraph{Policy backbones.}
We use GR00T N1.7~\cite{bjorck2025gr00t} and \piofive~\cite{intelligence2025pi05} as pretrained policy backbones.
For GR00T N1.7, we use the official implementation\footnote{\url{https://github.com/Nvidia/Isaac-GR00T}} and pretrained checkpoint\footnote{\url{https://huggingface.co/nvidia/GR00T-N1.7-3B}}.
For \piofive, we use the LeRobot implementation\footnote{\url{https://github.com/huggingface/lerobot}} and pretrained checkpoint\footnote{\url{https://huggingface.co/lerobot/pi05_base}}.

\paragraph{Model hyperparameters.}
For both backbones, we use $N=4$ demonstrations with 16-step action chunks, each mapped to $M=8$ tokens by a two-layer MLP projector (hidden dimension 1024, SiLU).
We apply rank-8 LoRA with $\alpha=16$ and a dropout of 0.05 to all linear projections of the vision--language backbone except the language-model output head.
The projector is trained from scratch, and the action head is fully fine-tuned.

\paragraph{Optimization.}
We train both models with AdamW~\cite{loshchilov2019adamw} using a batch size of 128, a weight decay of $10^{-5}$, and a 250-step linear warmup followed by cosine decay.
The peak learning rate is $10^{-4}$ for GR00T N1.7 and $2.5\times10^{-5}$ for \piofive, shared across all trainable parameters.
Training uses four NVIDIA H100 GPUs for RoboTwin 2.0 and real-world experiments and four NVIDIA A100 GPUs for LIBERO.

\subsection{LIBERO}
\label{appx:libero_setup}

\paragraph{Policy details.}
Each policy receives two RGB images at a resolution of $224\times224$ (one third-person view and one wrist-camera view), a language instruction, and a 7-dimensional vector of joint and gripper positions.
It predicts relative changes in the end-effector pose over the next 16 steps and executes the first 8 steps.

\paragraph{Post-training and evaluation set.}

We use LIBERO-90 for post-training, which contains 90 short-horizon tasks across 20 scenes.
We evaluate on four task suites disjoint from LIBERO-90: LIBERO-Spatial, LIBERO-Object, LIBERO-Goal, and LIBERO-Long.
Spatial varies object arrangements, Object varies target objects, Goal varies task objectives, and Long evaluates long-horizon tasks requiring multiple manipulation steps.
We define a \emph{task} by its language instruction and scene.
\Cref{tab:main-details} reports evaluation results with standard deviations for both VLA backbones.

\paragraph{Evaluation protocol.}
We evaluate each task over 50 rollouts using 10 parallel environments on a single NVIDIA A100 GPU, with a maximum of 720 environment steps per rollout.
We use the 50 predefined initial states provided by LIBERO, assigning five rollouts to each environment.

\subsection{RoboTwin 2.0}
\label{appx:robotwin_setup}

\paragraph{Policy details.}
Each policy receives three RGB images at a resolution of $240\times320$ (one head-camera view and two wrist-camera views), a language instruction, and a 14-dimensional vector of joint and gripper positions.
It predicts absolute joint and gripper positions for the next 16 steps and executes the first 8 steps.

\paragraph{Post-training and evaluation set.}
\begin{table}[t]
    \centering
    \small
    \caption{
    \textbf{Post-training tasks on RoboTwin 2.0.}
    We use ten tasks grouped into the two categories used for evaluation.
    }
    \label{tab:robotwin-posttrain}

    \renewcommand{\arraystretch}{1.1}
    \begin{tabularx}{\linewidth}{>{\raggedright\arraybackslash}p{0.33\linewidth}>{\raggedright\arraybackslash}X}
    \toprule
    Task & Description \\
    \midrule

    \multicolumn{2}{l}{\textit{MoveObject}} \\
    \addlinespace[2pt]
    \quad MoveStaplerPad & Move the stapler onto the mat. \\
    \quad PlaceFan & Place the fan on the mat, facing the robot. \\
    \quad PlaceMousePad & Place the mouse on the mat. \\
    \quad GrabRoller & Grasp and lift the roller with both arms. \\
    \quad HangingMug & Reorient and hang the mug. \\
    \quad PlaceBurgerFries & Place the burger and fries on the tray. \\

    \midrule
    \multicolumn{2}{l}{\textit{Manipulate}} \\
    \addlinespace[2pt]
    \quad ClickBell & Press the bell's top center. \\
    \quad StampSeal & Stamp the target mat. \\
    \quad ShakeBottle\newline\hspace*{1em}Horizontally & Shake the bottle horizontally with an appropriate arm. \\
    \quad DumpBinBigbin & Grab the small bin and pour the balls into the large bin. \\

    \bottomrule
    \end{tabularx}
\end{table}

We select ten post-training tasks covering single- and dual-arm manipulation in two categories: \emph{MoveObject} tasks change the position or orientation of an object, and \emph{Manipulate} tasks operate an object or use it as a tool.
\Cref{tab:robotwin-posttrain} lists six MoveObject and four Manipulate tasks for post-training.
For evaluation, we select seven tasks held out from post-training: three MoveObject tasks and four Manipulate tasks involving pressing, switching, and opening.
Since switching and opening do not appear in post-training, the Manipulate tasks evaluate adaptation to new object interactions.
We define a \emph{task} by its task name, since instructions are paraphrased across episodes.
Each task has 50 demonstrations.
The task list and per-task success rates are reported in~\cref{tab:robotwin_per_task}.
 
\paragraph{Evaluation protocol.}
We use the default simulation settings, including the Easy initial configuration and ray-tracing rendering.
We evaluate each task over 50 rollouts using 10 parallel environments on two NVIDIA H100 GPUs, assigning five rollouts to each environment.
For rollout time limit, we use the default values in the code.

\subsection{Real-World Experiments}
\label{appx:realworld_setup}

\begin{table*}[t]
    \centering
    \caption{
    \textbf{Real-world scoring rubric.}
    Each rollout receives the highest applicable score.
    Placement success requires the object to remain stable for 2 seconds after release, and press success requires holding the press for 2 seconds.
    }
    \label{tab:rubric}

    \small
    \setlength{\tabcolsep}{4pt}
    \renewcommand{\arraystretch}{1.15}
    \begin{tabularx}{\linewidth}{@{}lXXXXX@{}}
    \toprule
    Task & 0\% & 25\% & 50\% & 75\% & 100\% \\
    \midrule

    PnPLemon
    & No approach
    & Reach lemon
    & Grasp and lift
    & Carry near plate
    & Release on plate \\

    \addlinespace
    StackCube
    & No approach
    & Reach red cube
    & Grasp and lift
    & Carry near green cube
    & Stack and release \\

    \addlinespace
    PressStapler
    & No approach
    & Reach stapler
    & Contact top
    & Partial press
    & Full press \\

    \bottomrule
    \end{tabularx}
\end{table*}

\paragraph{Setup details.}
Our real-world experiments use a single 6-DoF UR10e robotic arm with a Robotiq 2F-85 parallel gripper.
For visual observations, we provide VLA policies with two $224\times224$ RGB images at 30 Hz from RealSense D455 cameras: a third-person view and a wrist view.
For proprioceptive input, we use absolute joint positions.
Policies are trained to predict 16-step action chunks of relative end-effector pose changes and binary gripper commands at 30 Hz and execute the first eight steps of each chunk.

\paragraph{Post-training and evaluation tasks.}
We consider seven tasks: four for post-training and three held out for evaluation.
For each task, we collect 24 teleoperated demonstrations using GELLO~\cite{wu2024gello}.
During data collection, we randomize the initial end-effector position within a $20\times20\times20$\,cm region.
We group demonstrations by the task IDs listed below.
For post-training, we use:
\begin{itemize}[leftmargin=2em]
    \item PnPCarrot: \texttt{put the carrot on the towel}
    \item PlaceDoll: \texttt{place the doll on the right of the timer}
    \item HangTape: \texttt{hang the tape on the peg}
    \item PlaceFruitsBasket: \texttt{put the orange and the banana in the basket}
\end{itemize}
For evaluation, we use:
\begin{itemize}[leftmargin=2em]
    \item PnPLemon: \texttt{put the lemon on the plate}
    \item StackCube: \texttt{stack the red cube on the green cube}
    \item PressStapler: \texttt{press the stapler}
\end{itemize}
PnPLemon involves an object not seen during post-training, StackCube requires precise placement on a small target, and PressStapler requires a pressing behavior not covered by the post-training tasks.

\paragraph{Evaluation protocol.}
We evaluate each task over 24 rollouts from a fixed initial end-effector pose, two from each of the 12 object positions, with objects varying within a $10\times10$\,cm region.
For each task, we set the time limit to three times the duration of its longest demonstration trajectory.
Inference runs on an NVIDIA RTX PRO 5000 Blackwell GPU.
Following prior work~\cite{kim2024openvla,intelligence2025pi05,driess2025knowledge}, we report mean success scores (\%) with partial credit for task progress, using the rubric in~\cref{tab:rubric}.

\subsection{Evaluation Scope}
\label{appx:evaluation_scope}

Across all benchmarks, evaluation tasks are excluded from post-training, although scenes and objects may overlap.
This setting assesses whether policies can use demonstrations to adapt to new task goals and interactions.
In LIBERO, LIBERO-Long shares scenes with LIBERO-90 under the LIBERO-100 split but consists of longer-horizon tasks, whereas LIBERO-Spatial, LIBERO-Object, and LIBERO-Goal use scenes not included in LIBERO-90 and vary object arrangements, target objects, and task goals, respectively.
The held-out RoboTwin 2.0 tasks involve new task goals and object interactions (\eg, switching and opening) and our real-world tasks include a new object and a behavior not seen during post-training.
We further evaluate robustness to differences between query and demonstration scenes in~\cref{appx:diff-scene}.

\section{Simulation and Real-World Results}
\label{sec:additional_results_supp}

This section supplements the simulation and real-world experiments in~\cref{subsec:simulation_results,subsec:realworld_results}.
We report the simulation benchmark results with standard deviations (\cref{appx:detailed_results}), the stage-wise real-world results (\cref{appx:realworld_detail}), and the robustness of \ours across training seeds (\cref{appx:training_seeds}).
Unless otherwise specified, all experiments use GR00T N1.7.

\subsection{Simulation Benchmarks}
\label{appx:detailed_results}

\begin{table*}[t]
    \centering
    \caption{
    \textbf{Success rates (\%) on LIBERO with GR00T N1.7 and \piofive.}
    Policies are post-trained on LIBERO-90 and evaluated on four held-out task suites.
    We report mean $\pm$ sample standard deviation across three evaluation seeds, with 50 rollouts per task per seed.
    Avg. is computed within each seed before aggregation.
    Best and second-best results within each backbone are \textbf{bold} and \underline{underlined}, respectively.
    Detailed results of~\cref{tab:main,tab:pi05}.
    }
    \label{tab:main-details}

    \setlength{\tabcolsep}{3pt}
    \renewcommand{\arraystretch}{1.1}
    \resizebox{\textwidth}{!}{%
    \begin{tabular}{lcccccc ccccc}
    \toprule

    & \multicolumn{5}{c}{GR00T N1.7}
    &
    & \multicolumn{5}{c}{\piofive} \\
    \cmidrule(lr){2-6}
    \cmidrule(lr){8-12}

    Method
    & Spatial & Object & Goal & Long & Avg.
    &
    & Spatial & Object & Goal & Long & Avg. \\
    \midrule

    SFT (Post-Train Set)
    & 21.1\std{0.5}
    & 17.3\std{0.6}
    & 21.9\std{1.5}
    & 10.3\std{0.6}
    & 17.6\std{0.4}
    &
    & 46.7\std{0.7}
    & 2.4\std{0.6}
    & \underline{35.2\std{0.5}}
    & 14.1\std{0.8}
    & 24.6\std{0.1} \\

    RICL {\footnotesize\color{blue}(CoRL25)}
    & \underline{48.2\std{2.7}}
    & \underline{55.8\std{1.7}}
    & 41.3\std{1.2}
    & \underline{15.1\std{0.5}}
    & \underline{40.1\std{1.3}}
    &
    & 37.9\std{2.8}
    & \underline{24.9\std{0.9}}
    & 25.9\std{1.1}
    & 15.3\std{1.9}
    & 26.0\std{0.6} \\

    RA-VLA {\footnotesize\color{blue}(ICML26)}
    & 41.5\std{1.0}
    & 39.5\std{0.6}
    & 38.8\std{1.5}
    & 8.1\std{0.8}
    & 32.0\std{0.5}
    &
    & 9.5\std{0.1}
    & 4.3\std{0.8}
    & 15.4\std{2.6}
    & 3.1\std{1.2}
    & 8.1\std{0.6} \\

    CoVer-VLA {\footnotesize\color{blue}(ECCV26)}
    & 30.7\std{0.5}
    & 13.9\std{0.8}
    & 13.6\std{1.2}
    & 5.0\std{0.7}
    & 15.8\std{0.5}
    &
    & \underline{48.7\std{1.2}}
    & 5.5\std{0.8}
    & 33.8\std{0.7}
    & 13.7\std{0.6}
    & 25.4\std{0.3} \\

    ReCAP {\footnotesize\color{blue}(NeurIPSW26)}
    & 37.8\std{1.1}
    & 48.4\std{1.5}
    & \underline{53.7\std{1.7}}
    & 13.7\std{1.3}
    & 38.4\std{0.5}
    &
    & 31.7\std{0.4}
    & \textbf{37.6\std{2.9}}
    & 30.3\std{1.4}
    & \underline{26.0\std{3.5}}
    & \underline{31.4\std{1.3}} \\

    \rowcolor{cvprblue!10}
    \ours (Ours)
    & \textbf{71.9\std{0.7}}
    & \textbf{76.3\std{0.9}}
    & \textbf{59.5\std{1.3}}
    & \textbf{38.3\std{1.4}}
    & \textbf{61.5\std{0.2}}
    &
    & \textbf{52.5\std{1.1}}
    & 22.2\std{1.8}
    & \textbf{38.2\std{0.0}}
    & \textbf{27.1\std{0.6}}
    & \textbf{35.0\std{0.8}} \\

    \bottomrule
    \end{tabular}%
    }
\end{table*}

\begin{table*}[t]
    \centering
    \caption{
    \textbf{Per-task success rates (\%) on RoboTwin 2.0 with GR00T N1.7.}
    Policies are post-trained on ten tasks and evaluated on seven held-out tasks in two categories.
    We report mean $\pm$ sample standard deviation across three evaluation seeds, with 50 rollouts per task per seed.
    Avg. is computed over all seven tasks within each seed before aggregation.
    Best and second-best results are \textbf{bold} and \underline{underlined}, respectively.
    Detailed results of~\cref{tab:robotwin}.
    }
    \label{tab:robotwin_per_task}

    \resizebox{\textwidth}{!}{%
    \begin{tabular}{lcccccccc}
    \toprule

    & \multicolumn{3}{c}{MoveObject}
    & \multicolumn{4}{c}{Manipulate}
    & \\
    \cmidrule(lr){2-4}
    \cmidrule(lr){5-8}

    Method
    & \shortstack{Adjust\\Bottle}
    & \shortstack{Rotate\\QRCode}
    & \shortstack{MovePlayingcard\\Away}
    & \shortstack{Press\\Stapler}
    & \shortstack{Turn\\Switch}
    & \shortstack{Open\\Laptop}
    & \shortstack{Open\\Microwave}
    & Avg. \\
    \midrule

    SFT (Post-Train Set)
    & 0.0\std{0.0}
    & 0.0\std{0.0}
    & 0.0\std{0.0}
    & 66.0\std{6.9}
    & 6.0\std{0.0}
    & 0.0\std{0.0}
    & \underline{24.7\std{8.3}}
    & 13.8\std{1.7} \\

    RICL {\footnotesize\color{blue}(CoRL25)}
    & \underline{34.0\std{8.7}}
    & \underline{0.7\std{1.2}}
    & \textbf{15.3\std{3.1}}
    & \underline{92.7\std{1.2}}
    & 2.7\std{3.1}
    & \underline{15.3\std{4.2}}
    & 2.7\std{1.2}
    & \underline{23.3\std{0.9}} \\

    RA-VLA {\footnotesize\color{blue}(ICML26)}
    & 2.7\std{2.3}
    & 0.0\std{0.0}
    & 4.0\std{3.5}
    & 42.7\std{4.6}
    & 8.0\std{0.0}
    & 9.3\std{1.2}
    & 21.3\std{6.4}
    & 12.6\std{0.6} \\

    CoVer-VLA {\footnotesize\color{blue}(ECCV26)}
    & 0.0\std{0.0}
    & 0.0\std{0.0}
    & 0.0\std{0.0}
    & 68.0\std{3.5}
    & 5.3\std{1.2}
    & 0.0\std{0.0}
    & 8.0\std{0.0}
    & 11.6\std{0.3} \\

    ReCAP {\footnotesize\color{blue}(NeurIPSW26)}
    & 29.3\std{3.1}
    & \textbf{4.7\std{3.1}}
    & \underline{10.0\std{9.2}}
    & 15.3\std{5.8}
    & \underline{10.7\std{8.3}}
    & \textbf{28.7\std{4.6}}
    & 24.0\std{4.0}
    & 17.5\std{0.9} \\

    \rowcolor{cvprblue!10}
    \ours (Ours)
    & \textbf{49.3\std{8.3}}
    & \underline{0.7\std{1.2}}
    & 6.0\std{5.3}
    & \textbf{97.3\std{1.2}}
    & \textbf{14.0\std{4.0}}
    & 13.3\std{6.1}
    & \textbf{29.3\std{4.2}}
    & \textbf{30.0\std{0.9}} \\

    \bottomrule
    \end{tabular}%
    }
\end{table*}

\Cref{tab:main-details} reports the LIBERO results in~\cref{tab:main,tab:pi05} with standard deviations across evaluation seeds.
\ours achieves the highest average success rate on both backbones, GR00T N1.7 and \piofive, with small standard deviations.
\Cref{tab:robotwin_per_task} breaks down the RoboTwin 2.0 results in~\cref{tab:robotwin} by task.
\ours achieves the highest success rate on four of the seven held-out tasks and the highest average.
Consistent with~\cref{subsec:simulation_results}, SFT and CoVer-VLA fail on all MoveObject tasks, whereas methods using demonstrations complete some of them.

\subsection{Real-World Experiments}
\label{appx:realworld_detail}

\begin{figure*}[t]
    \centering
    \includegraphics[width=\linewidth]{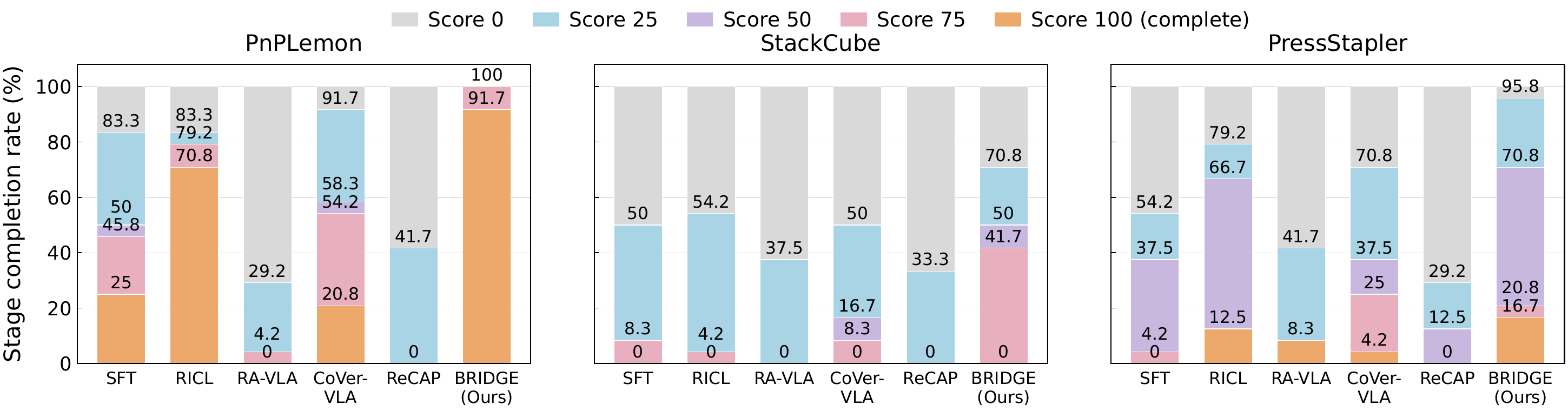}
    \caption{
    \textbf{Stage-wise success scores on a real-world UR10e robot with GR00T N1.7.}
    Policies are post-trained on four tasks and evaluated on three held-out tasks.
    Stacked bars show the distribution of scores over 24 rollouts per task, and numbers indicate the percentage of rollouts reaching at least the corresponding score.
    A score of 100 denotes full task completion.
    Scores follow the rubric in~\cref{tab:rubric}.
    Detailed results of~\cref{tab:realworld}.
    }
    \label{fig:realworld-detail-results}
\end{figure*}

\Cref{fig:realworld-detail-results} breaks down the real-world success scores in~\cref{tab:realworld} by task stage, following the rubric in~\cref{tab:rubric}.
\ours progresses further than the baselines on all three tasks.
On \emph{PnPLemon}, it completes 91.7\% of rollouts, failing only at the final release.
On \emph{StackCube}, no method completes the task, but \ours carries the cube near the target in 41.7\% of rollouts, compared with at most 8.3\% for the baselines.
On \emph{PressStapler}, \ours reaches the stapler and contacts its top most often.
In contrast, RA-VLA and ReCAP score 0 in most of their rollouts.

\subsection{Robustness Across Training Seeds}
\label{appx:training_seeds}

\begin{table}[t]
    \centering
    \caption{
    \textbf{Success rates (\%) of \ours across training seeds.}
    \ours is post-trained on LIBERO-90 using three independent training seeds and evaluated on four held-out LIBERO suites.
    We report mean $\pm$ sample standard deviation.
    Avg. is computed across the four suites with equal weight.
    }
    \label{tab:training_seeds}
    \resizebox{\columnwidth}{!}{%
    \begin{tabular}{lccccc}
        \toprule
        Training Seed & Spatial & Object & Goal & Long & Avg. \\
        \midrule
        Seed \#1 & 72.6 & 75.4 & 59.4 & 39.2 & 61.7 \\
        Seed \#2 & 74.4 & 80.0 & 61.6 & 37.2 & 63.3 \\
        Seed \#3 & 73.8 & 78.0 & 57.8 & 32.8 & 60.6 \\
        \midrule
        Mean $\pm$ Std.
        & 73.6\std{0.9}
        & 77.8\std{2.3}
        & 59.6\std{1.9}
        & 36.4\std{3.3}
        & \textbf{61.9\std{1.4}} \\
        \bottomrule
    \end{tabular}%
    }
\end{table}

The results in~\cref{appx:detailed_results} capture variation across evaluation seeds.
To also assess variation from training, we post-train \ours with three independent training seeds and evaluate each on four held-out LIBERO suites.
As shown in~\cref{tab:training_seeds}, \ours achieves an average success rate of 61.9\% with a standard deviation of 1.4 percentage points, consistent with the result in~\cref{tab:main} (61.5\%), suggesting that the gains of \ours are robust to the training seed.

\section{Demonstration Utilization Analyses}
\label{sec:demo_utilization_supp}

This section extends the demonstration utilization analyses in~\cref{subsec:demonstration-usage}.
We evaluate additional corruption types (\cref{appx:detailed_results_corruption}), the use of demonstration instructions (\cref{appx:language-instruction}), and a wider range of demonstration similarity (\cref{appx:similarity}), analyze how \ours uses observation--action mappings within demonstrations through action-shift and pairing analyses (\cref{appx:querypastesuppl}), and examine attention to demonstration observations across VLA backbones (\cref{appx:attention_analysis}).
Unless otherwise specified, all experiments use GR00T N1.7.

\subsection{Detailed Demonstration Corruption Results}
\label{appx:detailed_results_corruption}

\begin{table}[t]
    \centering
    \newcommand{\rel}[1]{\,{\footnotesize\color{gray}(#1)}}
    \caption{
    \textbf{Effect of demonstration corruption with additional corruption types and baseline method.}
    Average success rates (\%) across four held-out LIBERO suites.
    Each demonstration modality is corrupted separately at test time while the query is unchanged.
    \emph{No corruption} uses unmodified demonstrations (\textbf{bold}).
    Gray numbers show the relative change (\%) from \emph{No corruption}.
    \emph{Swap}: swapped among demonstrations;
    \emph{Gaussian}: Gaussian noise ($\sigma=0.5$);
    \emph{Diff. task}: from a different task;
    \emph{Rand.}: random tokens from LIBERO-90 instructions (\emph{LIBERO}) or the full vocabulary (\emph{all}).
    Extended results of~\cref{tab:modality}.
    }
    \label{tab:modality-detail}

    \small
    \setlength{\tabcolsep}{5pt}
    \renewcommand{\arraystretch}{1.12}
    \resizebox{\linewidth}{!}{%
    \begin{tabular}{@{}lcccc@{}}
        \toprule
        Corruption type & RICL & RA-VLA & ReCAP & \ours \\
        \midrule

        No corruption
        & \textbf{40.1} & \textbf{32.0} & \textbf{38.4} & \textbf{61.5} \\
        \midrule

        \rowcolor{gray!12}
        \multicolumn{5}{l}{\emph{Observations}} \\
        \quad Swap
        & 40.9\rel{$+2.0$} & 32.5\rel{$+1.6$} & 40.2\rel{$+4.7$} & 60.1\rel{$-2.3$} \\
        \quad Black
        & 40.1\rel{$0.0$} & 32.9\rel{$+2.8$} & 39.1\rel{$+1.8$} & 43.0\rel{$-30.1$} \\
        \quad Gaussian
        & 40.6\rel{$+1.2$} & 33.5\rel{$+4.7$} & 40.7\rel{$+6.0$} & 48.1\rel{$-21.8$} \\
        \quad Diff. task
        & 38.7\rel{$-3.5$} & 32.5\rel{$+1.6$} & 40.5\rel{$+5.5$} & 54.0\rel{$-12.2$} \\

        \addlinespace[2pt]
        \rowcolor{gray!12}
        \multicolumn{5}{l}{\emph{Instructions}} \\
        \quad Rand. (all)
        & 41.9\rel{$+4.5$} & 32.7\rel{$+2.2$} & 42.0\rel{$+9.4$} & 43.8\rel{$-28.8$} \\
        \quad Rand. (LIBERO)
        & 42.2\rel{$+5.2$} & 33.1\rel{$+3.4$} & 41.3\rel{$+7.6$} & 48.8\rel{$-20.7$} \\
        \quad Diff. task
        & 40.7\rel{$+1.5$} & 32.4\rel{$+1.3$} & 41.7\rel{$+8.6$} & 59.9\rel{$-2.6$} \\

        \addlinespace[2pt]
        \rowcolor{gray!12}
        \multicolumn{5}{l}{\emph{Actions}} \\
        \quad Swap
        & 40.5\rel{$+1.0$} & 33.3\rel{$+4.1$} & 34.7\rel{$-9.6$} & 60.0\rel{$-2.4$} \\
        \quad Gaussian
        & 29.3\rel{$-26.9$} & 23.8\rel{$-25.6$} & 12.4\rel{$-67.7$} & 48.0\rel{$-22.0$} \\
        \quad Diff. task
        & 0.2\rel{$-99.5$} & 0.0\rel{$-100$} & 0.0\rel{$-100$} & 0.8\rel{$-98.7$} \\

        \bottomrule
    \end{tabular}%
    }
\end{table}

\begin{figure}[t]
    \centering
    \includegraphics[width=\linewidth]{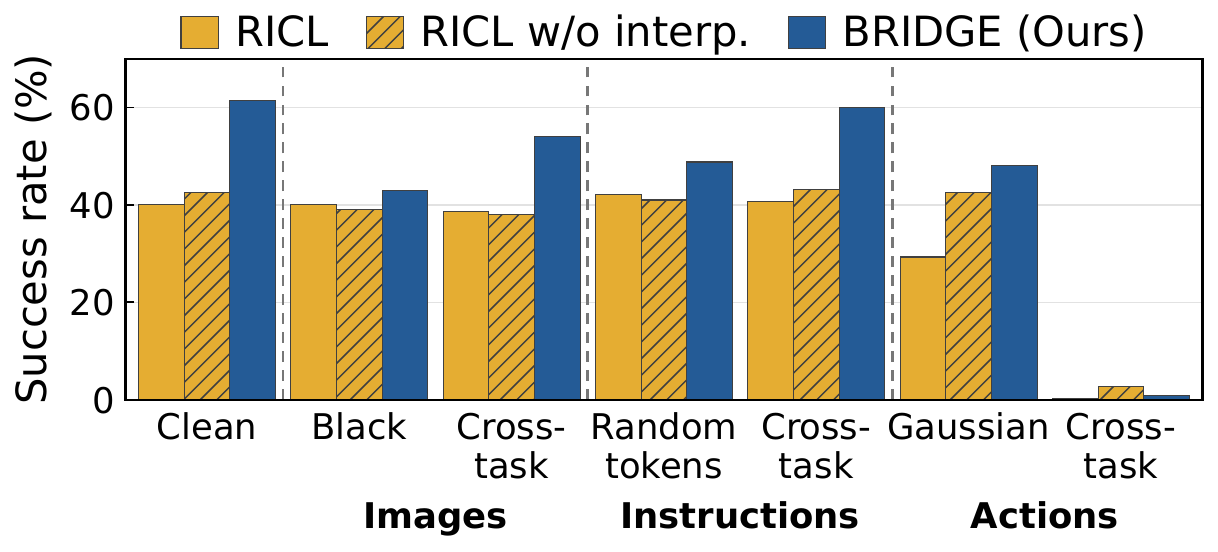}
    \caption{
    \textbf{Effect of action interpolation on demonstration corruption.}
    Average success rates (\%) across four held-out LIBERO suites with GR00T N1.7.
    We compare RICL, a RICL variant trained and evaluated without action interpolation, and \ours.
    Each demonstration modality is corrupted separately at test time while the query is unchanged.
    }
    \label{fig:ricl-nointerp-corruption}
\end{figure}

\paragraph{Additional corruption types.}
\Cref{tab:modality-detail} extends~\cref{tab:modality} with additional corruption types.
We additionally evaluate RA-VLA.
Consistent with~\cref{tab:modality}, RICL, RA-VLA, and ReCAP change little or even improve under all observation and instruction corruptions, whereas \ours drops under every observation corruption that removes visual information.
Replacing instructions with random tokens also lowers the success rate of \ours, both when the tokens are sampled from the full vocabulary and when they are sampled from LIBERO-90 instructions, so its drop is not explained by out-of-distribution tokens alone.
Swapping observations or actions among the retrieved demonstrations barely affects RICL, RA-VLA, and \ours, since the retrieved demonstrations are close neighbors from the same task and swapping preserves most of their information.
In contrast, all three baselines drop substantially under action corruption with Gaussian noise, suggesting that their outputs depend mainly on demonstration actions.
All methods fail when actions come from a different task, indicating that demonstration actions remain a key source of task information.
Together, these results support the finding in~\cref{subsec:demonstration-usage} that \ours leverages all demonstration modalities, whereas the baselines rely primarily on demonstration actions.

\paragraph{RICL without action interpolation.}
RICL interpolates its predicted actions with retrieved demonstration actions during execution~(\cref{appx:vla_baselines}).
Action corruption can therefore affect its output directly through interpolation, rather than through the policy's use of demonstrations.
To separate these effects, we train and evaluate a RICL variant without interpolation under the same corruption settings.
As shown in~\cref{fig:ricl-nointerp-corruption}, this variant still does not exhibit substantial performance drops when demonstration observations or instructions are corrupted, whereas \ours exhibits larger drops.
These results suggest that RICL still underuses demonstration observations and instructions even without interpolation.

\subsection{Use of Demonstration Instructions}
\label{appx:language-instruction}

\begin{table}[t]
    \centering
    \caption{
    \textbf{Effect of demonstration instructions on LIBERO-Goal.}
    Success rates (\%) with GR00T N1.7.
    \emph{Standard} uses the original query and demonstration instructions.
    For \emph{Matched} and \emph{Unmatched}, the query instruction is
    replaced with \texttt{"complete the task."}.
    Demonstration instructions describe the target task (\emph{Matched})
    or a different task (\emph{Unmatched}).
    $\Delta$ denotes \emph{Unmatched} minus \emph{Matched} in percentage points.
    }
    \label{tab:language-instruction}

    \small
    \setlength{\tabcolsep}{4pt}
    \renewcommand{\arraystretch}{1.2}
    \resizebox{\linewidth}{!}{%
    \begin{tabular}{lcccc}
        \toprule
        & & \multicolumn{2}{c}{Demo.\ Instruction} & \\
        \cmidrule(lr){3-4}
        Method & Standard & Matched & Unmatched & $\Delta$ (pp, $\downarrow$) \\
        \midrule
        RICL {\footnotesize\color{blue}(CoRL25)}
        & 41.3\std{1.2}
        & 39.5\std{0.8}
        & 41.5\std{0.5}
        & $+1.9$\std{1.3} \\
        RA-VLA {\footnotesize\color{blue}(ICML26)}
        & 38.8\std{1.5} 
        & 40.6\std{1.1} 
        & 41.3\std{0.8} 
        & $+0.7$\std{1.6} \\
        ReCAP {\footnotesize\color{blue}(NeurIPSW26)}
        & 53.7\std{1.7}
        & 55.9\std{2.5}
        & 58.2\std{3.3}
        & $+2.3$\std{1.6} \\
        \rowcolor{cvprblue!10}
        \ours (Ours)
        & \textbf{59.5\std{1.3}}
        & \textbf{58.3\std{1.2}}
        & \textbf{55.2\std{1.4}}
        & \textbf{$\mathbf{-3.1}$\std{0.3}} \\
        \bottomrule
    \end{tabular}%
    }
\end{table}
We examine whether \ours uses demonstration instructions to identify the task when the query instruction provides no task-specific guidance.
After demonstration retrieval, we replace the query instruction with \texttt{"complete the task."} and compare two conditions:
(1) retaining the original demonstration instructions (\ie, the policy can infer the target task from them) and
(2) replacing them with instructions from other tasks (\ie, the policy receives misleading task instructions).
This comparison tests the policy's reliance on demonstration instructions when the query instruction is uninformative.
We use LIBERO-Goal, whose tasks share the same objects and spatial relationships but differ in their goals~\cite{liu2023libero}.
This setting makes it difficult to identify the intended task from the current scene alone.
As shown in~\cref{tab:language-instruction}, replacing demonstration instructions slightly but consistently lowers \ours's success rate, whereas the baselines show no corresponding drop.
This suggests that \ours uses demonstration instructions as an additional source of task-specific guidance when the query instruction is uninformative.

\subsection{Effect of Demonstration Similarity}
\label{appx:similarity}

\begin{figure}[t]
    \centering
    \includegraphics[width=\linewidth]{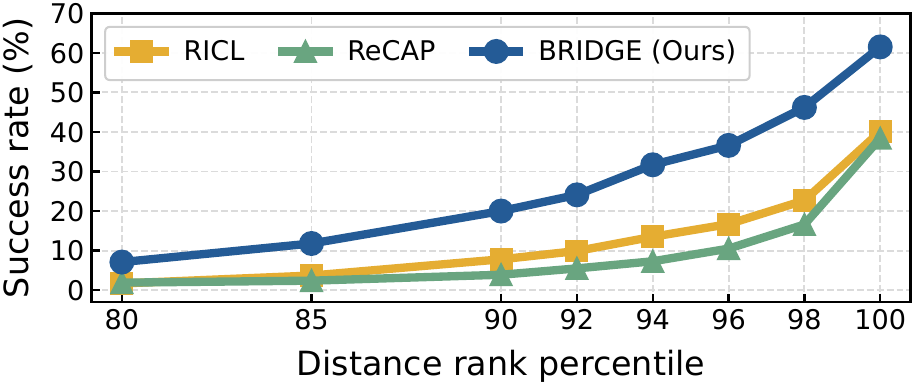}
    \caption{
    \textbf{Effect of less similar demonstrations over a wider range.}
    Average success rates (\%) across four held-out LIBERO suites with GR00T N1.7.
    We retrieve four demonstrations at percentile $p$ of the visual feature distance rank to the query ($p=100$ denotes top-4).
    For ReCAP, which retrieves demonstrations based on robot states, we rank demonstrations by state distance.
    Extended results of~\cref{fig:retrieval-rank}.
    }
    \label{fig:retrieval-rank-suppl}
\end{figure}

\begin{figure}[t]
    \centering
    \includegraphics[width=\linewidth]{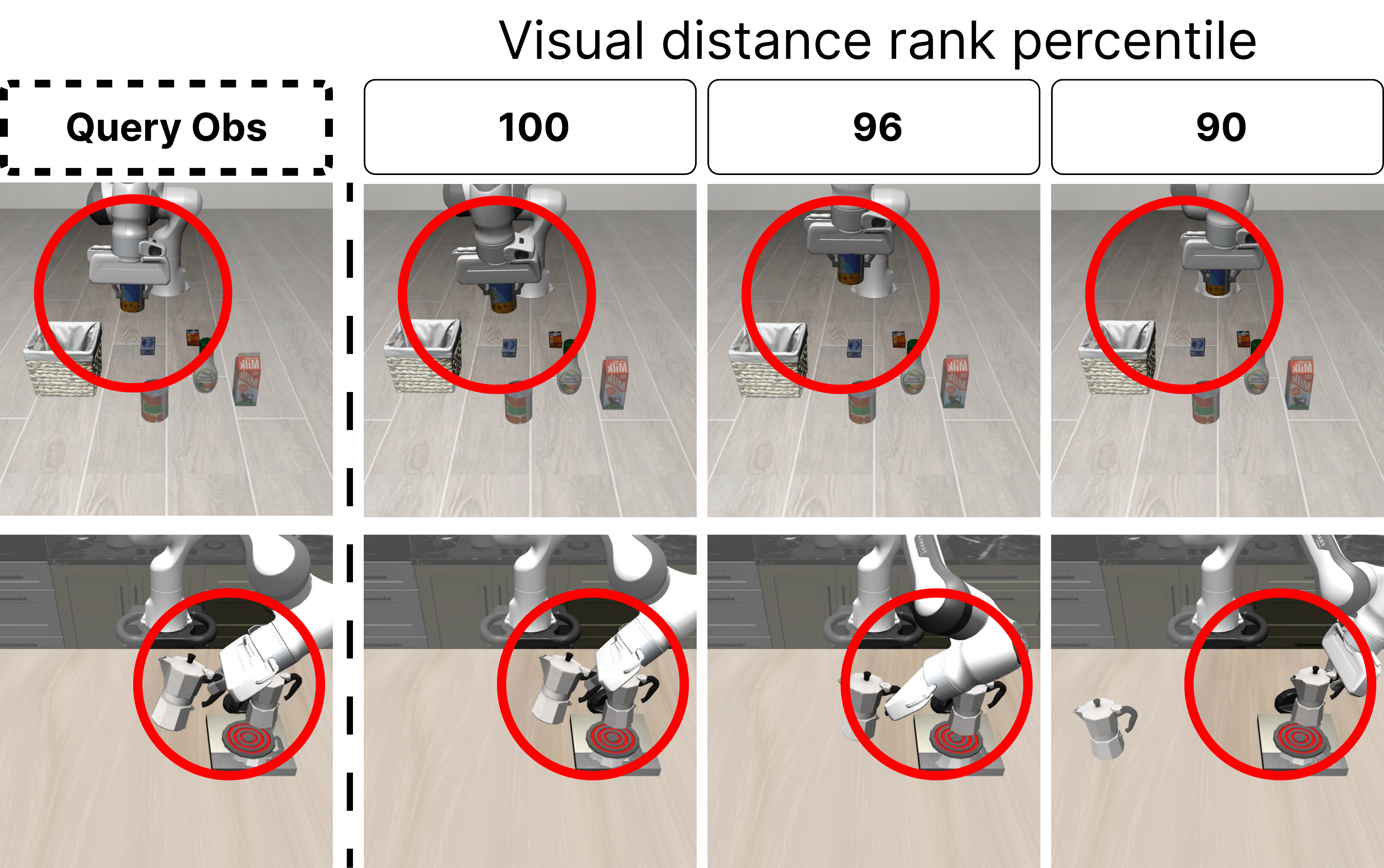}
    \caption{
    \textbf{Retrieved demonstrations across distance percentiles.}
    Each row shows a LIBERO task, with the query observation (left) and demonstration observations retrieved at percentile $p$ (right).
    Higher percentiles indicate smaller visual feature distances to the query ($p=100$ denotes top-4).
    }
    \label{fig:distance-quali}
\end{figure}

\Cref{fig:retrieval-rank} shows that \ours remains effective with less similar demonstrations.
\Cref{fig:retrieval-rank-suppl} extends this analysis to a wider range of percentiles and includes ReCAP.
\ours outperforms both baselines at every percentile.
ReCAP drops sharply once demonstrations become slightly less similar to the query (98th percentile).

To illustrate what lower percentiles correspond to, \cref{fig:distance-quali} shows demonstrations retrieved at different percentiles for two LIBERO tasks.
Demonstrations at lower percentiles differ from the query in robot configuration and the position of the manipulated object, while sharing similar scenes and object identities.
Thus, lower percentiles mainly reflect differences in manipulation state within the same task, which \ours handles better than the baselines.

\subsection{Observation--Action Mappings within Demonstrations}
\label{appx:querypastesuppl}
\label{appx:mapping}

\begin{table}[t]
\centering
\caption{
\textbf{Action-shift analysis.}
We use recorded queries from held-out LIBERO tasks and their top-4 retrieved demonstrations.
$d_{\mathrm{demo}}$ and $d_{\mathrm{gt}}$ denote the RMS distances in normalized action space from the predicted action chunk to the nearest retrieved demonstration action chunk and to the ground-truth query action chunk, respectively.
\emph{Query-image replacement} replaces all demonstration images with the query images while keeping demonstration instructions and actions unchanged.
}
\label{tab:action_behavior}

\small
\setlength{\tabcolsep}{3pt}
\renewcommand{\arraystretch}{1.15}
\newlength{\olMethodW}\newlength{\olTmpW}\newlength{\olColW}
\settowidth{\olMethodW}{\ours~(Ours)}
\settowidth{\olTmpW}{RICL {\footnotesize (CoRL25)}}
\ifdim\olTmpW>\olMethodW \setlength{\olMethodW}{\olTmpW}\fi
\setlength{\olColW}{\dimexpr(\linewidth-\olMethodW-8\tabcolsep)/3\relax}

\begin{tabular}{b{\olMethodW}*{3}{>{\centering\arraybackslash}b{\olColW}}}
\toprule
& Original
& \multicolumn{2}{c}{Query-image replacement} \\
\cmidrule(lr){2-2}
\cmidrule(lr){3-4}

Method
& Queries with\newline $d_{\mathrm{demo}} < d_{\mathrm{gt}}$\newline (\%)
& Queries with\newline decreased\newline $d_{\mathrm{demo}}$ (\%)
& Mean rel.\newline change in\newline $d_{\mathrm{demo}}$ (\%) \\

\midrule
RICL {\footnotesize\color{blue}(CoRL25)}
& 71.5
& 49.9
& $-0.35$ \\

\rowcolor{cvprblue!10}
\ours (Ours)
& 55.8
& \textbf{87.5}
& $\mathbf{-6.36}$ \\

\bottomrule
\end{tabular}
\end{table}

\begin{table}[t]
\centering
\small
\caption{\textbf{Example contexts for the pairing analysis} ($j=2$, $j'=3$).
Each demonstration is shown as (observation, action), and bold entries differ from \emph{Original}.
Each follow rate compares the query prediction from the shown context with that from the same context with $a_2$ restored.}
\label{tab:pairing-example}
\begin{tabular}{lcccc}
\toprule
Case & $d_1$ & $d_2$ & $d_3$ & $d_4$ \\
\midrule
\emph{Original} & $(o_1, a_1)$ & $(o_2, a_2)$ & $(o_3, a_3)$ & $(o_4, a_4)$ \\
\midrule
\emph{No paste} & $(o_1, a_1)$ & $(o_2, \mathbf{a'})$ & $(o_3, a_3)$ & $(o_4, a_4)$ \\
\midrule
\emph{Paired}   & $(o_1, a_1)$ & $(\mathbf{o_q}, \mathbf{a'})$ & $(o_3, a_3)$ & $(o_4, a_4)$ \\
\emph{Unpaired} & $(o_1, a_1)$ & $(o_2, \mathbf{a'})$ & $(\mathbf{o_q}, a_3)$ & $(o_4, a_4)$ \\
\bottomrule
\end{tabular}
\end{table}

\begin{table}[t]
    \centering
    \caption{
    \textbf{Pairing of demonstration observations and actions.}
    Average follow rate (\%) of a replaced demonstration action for each case in \cref{tab:pairing-example}.
    The pairing effect is $\bar{f}_p-\bar{f}_u$.
    }
    \label{tab:mapping}

    \small
    \resizebox{\linewidth}{!}{%
    \begin{tabular}{lcccc}
        \toprule
        & \multicolumn{3}{c}{Follow rate (\%)} & \\
        \cmidrule(lr){2-4}
        Method & No paste & Paired & Unpaired & Pairing \\
               & $\bar{f}_{\varnothing}$ & $\bar{f}_p$ & $\bar{f}_u$ & $\bar{f}_p-\bar{f}_u$ \\
        \midrule
        w/o \compone and \comptwo & 9.7 & 10.4 & 10.3 & $+0.1$ \\
        \rowcolor{cvprblue!10}
        \ours (Ours)                    & 9.9 & 11.8 & 11.0 & $\mathbf{+0.8}$ \\
        \bottomrule
    \end{tabular}%
    }
\end{table}

\paragraph{Action-shift analysis.}
In~\cref{fig:retrieval-rank}, replacing demonstration observations with query observations lowers the success rate of \ours but barely affects RICL.
To see how this replacement changes action prediction, we replace all demonstration images with the query images for recorded queries from held-out LIBERO tasks, keeping the other elements unchanged~(\cref{tab:action_behavior}).
After replacement, the prediction of \ours moves toward the nearest demonstration action for 87.5\% of queries (mean relative change in $d_{\mathrm{demo}}$: $-6.36\%$), whereas RICL shows no systematic shift (49.9\%; $-0.35\%$).
RICL's predictions are already close to demonstration actions before replacement (71.5\% of queries).
Thus, when a demonstration's observation matches the query, \ours follows that demonstration's action, whereas RICL largely ignores demonstration observations, in line with~\cref{tab:modality}.

\paragraph{Pairing analysis.}
We further test, at the level of individual demonstrations, whether \ours uses each action together with its own observation.
For the top-4 demonstrations of a query, we replace the action $a_j$ of a randomly chosen demonstration $j$ with another action $a'$ from the same task, and paste the query observation $o_q$ into no demonstration (\emph{No paste}), demonstration $j$ (\emph{Paired}), or another demonstration $j'\neq j$ (\emph{Unpaired})~(\cref{tab:pairing-example}).
Here, $j$ and $j'$ are drawn uniformly at random.
Let $P\in\{\varnothing, p, u\}$ denote these three configurations, respectively.
We measure the \emph{follow rate} $f_P$ as
\begin{equation}
    f_P =
    \frac{
        \langle \hat{a}'_P-\hat{a}_P,\ a'-a_j\rangle
    }{
        \lVert a'-a_j\rVert_2^2
    },
    \label{eq:follow-rate}
\end{equation}
where $\hat{a}_P$ and $\hat{a}'_P$ are the query-action predictions under configuration $P$ before and after replacing $a_j$ with $a'$, respectively.
The follow rate thus measures how much of the change from $a_j$ to $a'$ the query prediction follows.
We average $f_P$ over 1,000 queries from the 40 held-out LIBERO tasks and denote the averages by $\bar{f}_{\varnothing}$, $\bar{f}_p$, and $\bar{f}_u$.
Since \emph{Paired} and \emph{Unpaired} add the same observation and differ in whether it accompanies $a'$, the \emph{pairing effect} $\bar{f}_p-\bar{f}_u$ tests whether the policy uses observation--action pairing; all demonstrations share the query's instruction, so only the observation can single out a demonstration.
As shown in~\cref{tab:mapping}, \ours shows a pairing effect of +0.8 percentage points (95\% bootstrap confidence interval over tasks: [0.7, 1.0]), whereas the variant without \compone and \comptwo~(\cref{tab:ablation}) shows almost none (+0.1; [0.0, 0.2]).
We exclude RICL, whose predictions barely respond to demonstration observations.
These results suggest that \ours uses observation--action pairing within each demonstration.

\subsection{Attention to Demonstration Observations}
\label{appx:attention_analysis}

\begin{figure*}[t]
    \centering
    \includegraphics[width=\textwidth]{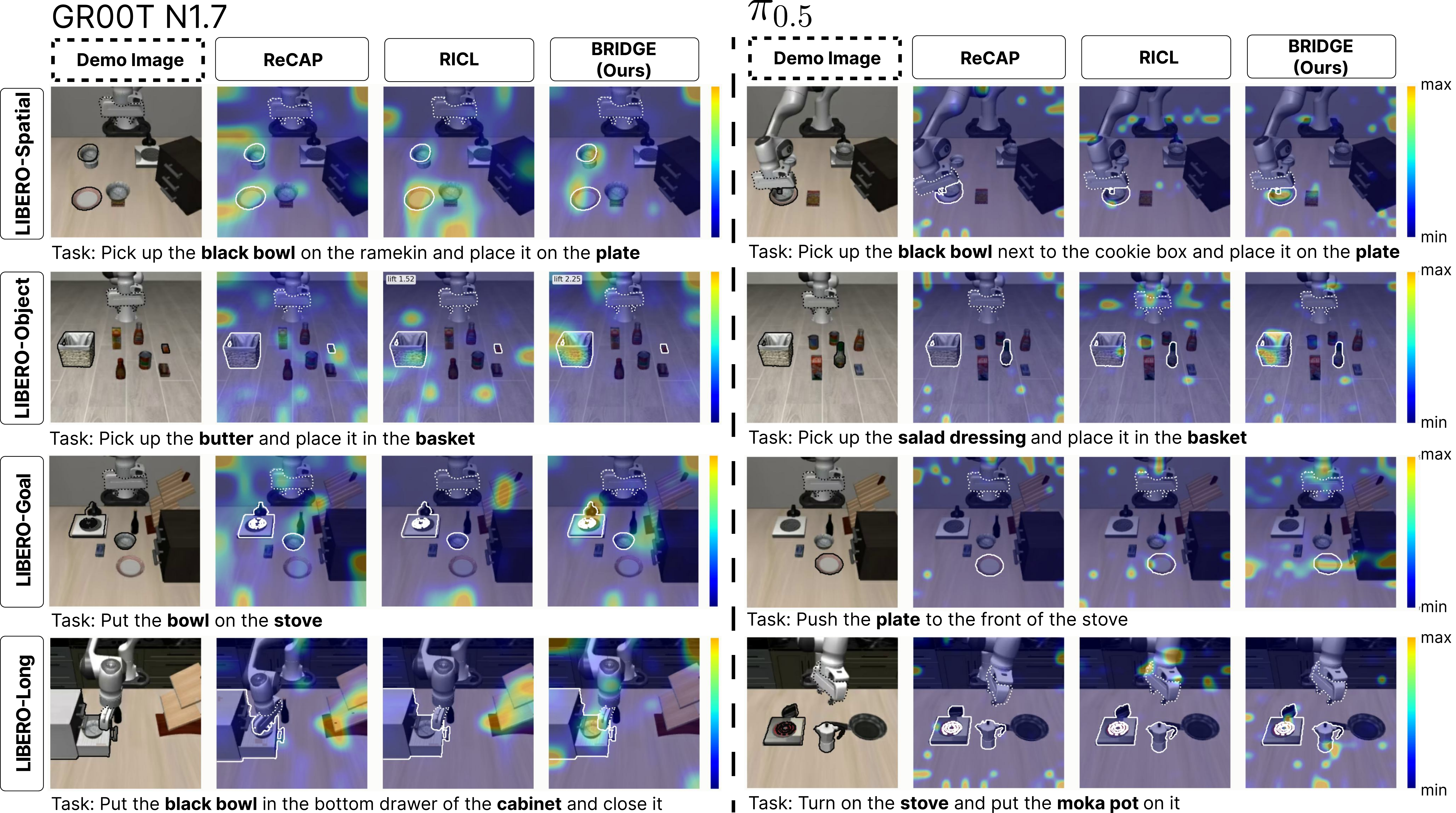}
    \caption{
    \textbf{Qualitative attention analysis across VLA backbones and LIBERO suites.}
    For a representative task from each of the four held-out LIBERO suites, we show a demonstration observation and attention from the corresponding action tokens to image patches in ReCAP, RICL, and \ours on GR00T N1.7 (left) and \piofive (right).
    Task-relevant objects are outlined with solid lines and the gripper with dotted lines.
    Extended results of~\cref{fig:own_action_qualitative}.
    }
    \label{fig:own_action_qualitative_full}
\end{figure*}

\begin{figure}[t]
  \centering
  \includegraphics[width=\columnwidth]{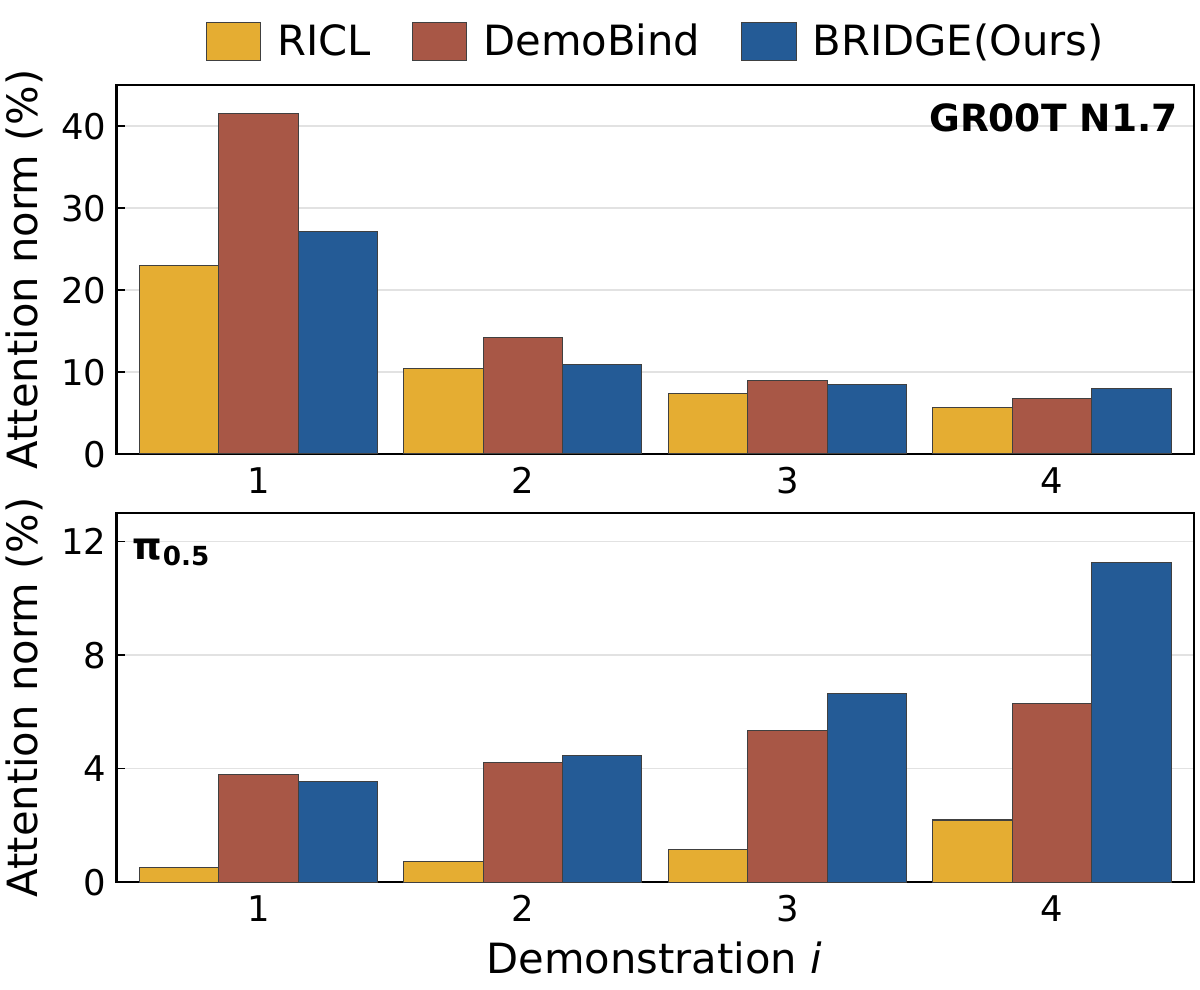}
  \caption{
  \textbf{Attention from demonstration action tokens to their own observations.}
  Attention norm from demonstration $i$'s action tokens to its own image, averaged over heads and the second half of the backbone layers with attention sinks removed.
  Top: GR00T~N1.7; bottom: \piofive.
  }
  \label{fig:own_attention}
\end{figure}

\paragraph{Qualitative analysis across backbones and suites.}
\Cref{fig:own_action_qualitative_full} extends~\cref{fig:own_action_qualitative} to ReCAP and \piofive, covering a representative task from each of the four held-out LIBERO suites.
Across both backbones, demonstration action tokens in \ours concentrate their attention on regions relevant to the demonstrated actions, such as the task-relevant objects and the gripper, whereas those in RICL and ReCAP often spread attention over less relevant objects or the background.
We exclude RA-VLA, whose demonstration action tokens do not attend to demonstration images since the two are not processed together in the backbone.
This suggests that \ours captures visual input--action mappings within demonstrations across tasks and VLA backbones.

\paragraph{Quantitative analysis.}
\compone is designed to bind each demonstration's action tokens to its own observation and instruction tokens.
To quantify this effect, we measure the attention norm from each demonstration's action tokens to its own image in the vision--language backbone.
We use the second half of the layers following Liu~\etal~\cite{liu2026seeing}, who show that shallow MLLM layers attend mainly to text, while deeper layers attend to localized visual evidence.
We compare RICL, \compone, and \ours.
As shown in~\cref{fig:own_attention}, \compone increases attention to the demonstration images at every demonstration position, for both GR00T~N1.7 and \piofive.
\ours's demonstration action tokens attend more to their own images.
Also, \ours further increases this attention for later demonstrations.

\section{Additional Analyses}
\label{sec:additional_analyses_supp}

This section extends the additional analyses in~\cref{subsec:analysis}.
We evaluate \ours with different retrieval pools (\cref{appx:poolsize}), numbers of demonstrations (\cref{appx:n-shot}), and retrievers (\cref{appx:retriever}), and under query scene perturbations (\cref{appx:diff-scene}).
We also compare training costs and evaluate a more efficient variant of \ours (\cref{supp:layer_selection}).
Unless otherwise specified, all experiments use GR00T N1.7.

\subsection{Effect of Retrieval Pool Size}
\label{appx:poolsize}

\begin{figure}[t]
    \centering
    \includegraphics[width=\linewidth]{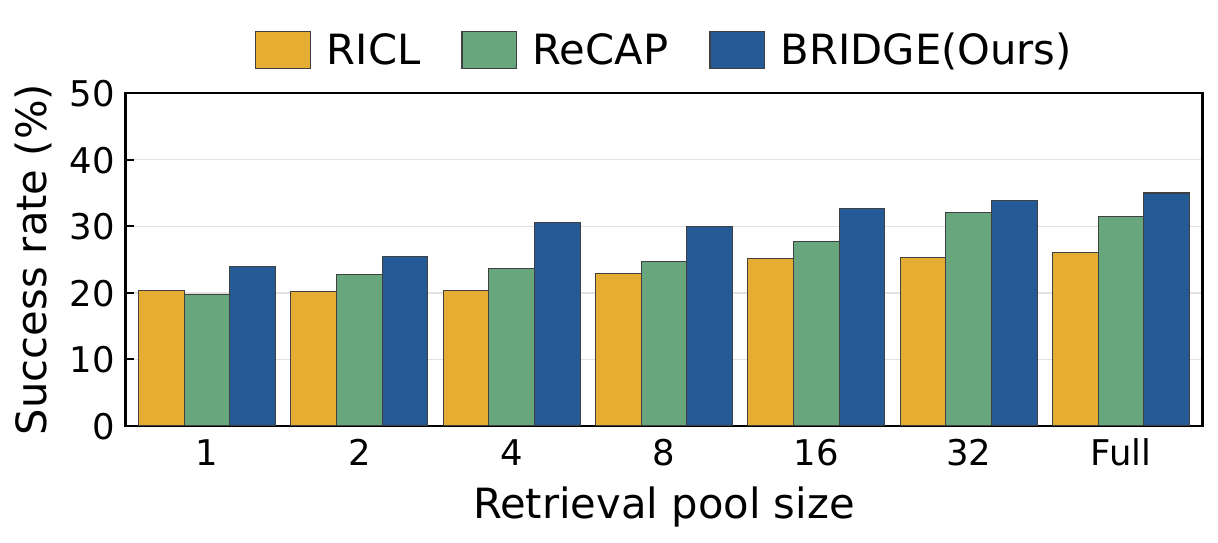}
    \caption{
    \textbf{Effect of retrieval pool size with \piofive.}
    Average success rates (\%) across four held-out LIBERO suites.
    Pool size denotes the number of available demonstration trajectories per task.
    Extended results of~\cref{fig:poolsize}.
    }
    \label{fig:poolsize_pi05}
\end{figure}

\begin{figure}[t]
    \centering
    \includegraphics[width=\columnwidth]{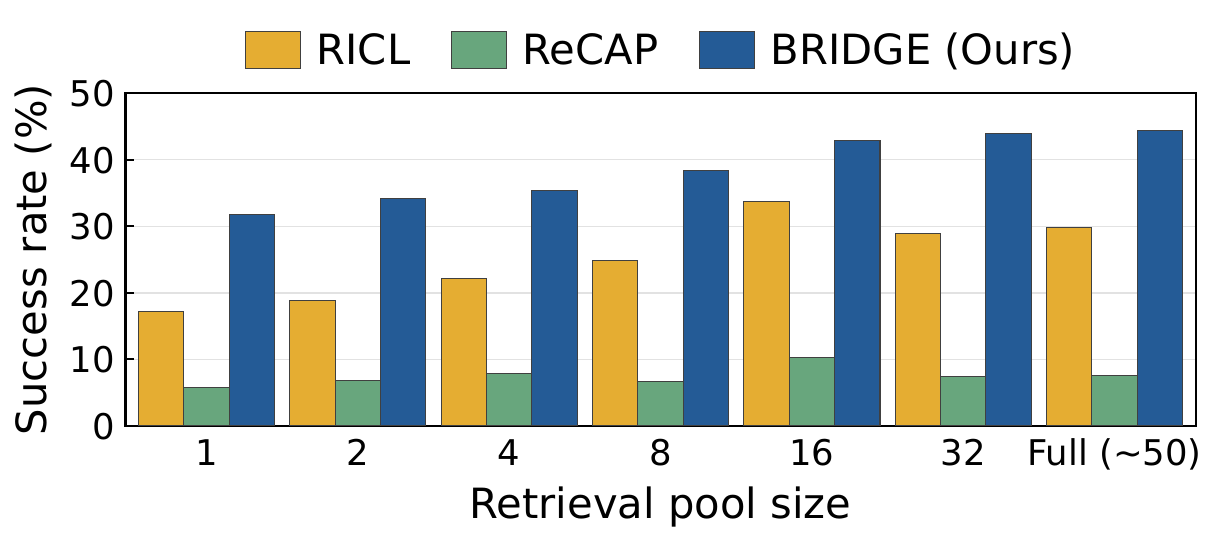}
    \caption{
    \textbf{Effect of retrieval pool size with suite-wide pools.}
    Average success rates (\%) across four held-out LIBERO suites.
    For each suite, a shared retrieval pool combines $K$ demonstrations sampled from every task in the suite.
    Pool size denotes $K$, with \emph{Full} corresponding to approximately 50 demonstrations per task.
    }
    \label{fig:poolsize_suite}
\end{figure}

\paragraph{Retrieval pool size with \piofive.}
We repeat the pool-size study in~\cref{fig:poolsize} with \piofive, using a randomly sampled subset of each task's demonstrations as the retrieval pool.
As shown in~\cref{fig:poolsize_pi05}, \ours outperforms RICL at every pool size and generally improves with larger pools, consistent with the results in~\cref{fig:poolsize}.

\paragraph{Suite-wide retrieval pools.}
\label{appx:suitewide_retrieval}
Our main experiments retrieve demonstrations from task-specific pools.
We further evaluate a more challenging setting in which, for each LIBERO suite, we randomly sample $K$ demonstrations from every task and combine them into a shared retrieval pool, allowing retrieval from any task in the suite.
As shown in~\cref{fig:poolsize_suite}, \ours outperforms RICL and ReCAP at every pool size.
With only one demonstration per task, \ours achieves a 31.7\% success rate, already surpassing RICL and ReCAP with their full pools.
While RICL improves moderately and ReCAP remains relatively insensitive to pool size, \ours benefits substantially from additional demonstrations.
These results suggest that \ours remains effective even when the retrieval pool contains demonstrations from multiple tasks, without requiring task-specific pools.

\subsection{Effect of the Number of Demonstrations Given as Context}
\label{appx:n-shot}

\begin{figure}[t]
    \centering
    \includegraphics[width=\columnwidth]{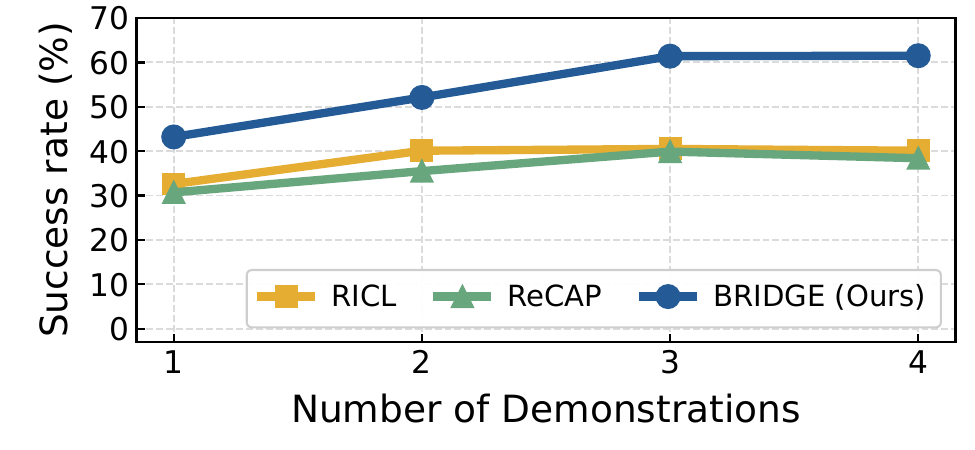}
    \caption{
    \textbf{Effect of the number of demonstrations.}
    Average success rates (\%) across four held-out LIBERO suites.
    The number of demonstrations denotes the number of samples $N$ given as context ($N=4$ in the main experiments).
    }
    \label{fig:nshot-gain}
\end{figure}

We vary the number of demonstration samples $N$ given as context during inference.
As shown in~\cref{fig:nshot-gain}, \ours outperforms RICL and ReCAP at every shot count.
Even with a single demonstration, \ours achieves a 43.2\% success rate, surpassing RICL and ReCAP, suggesting that it extracts task-relevant information even from one demonstration.
This suggests that \ours not only uses individual demonstrations effectively but also benefits from integrating information across multiple demonstrations.

\subsection{Effect of the Demonstration Retriever}
\label{appx:retriever}

\begin{table}[t]
\centering
\caption{
\textbf{Effect of the demonstration retriever.}
Average success rates (\%) across four held-out LIBERO suites.
\ours is post-trained and evaluated with each retriever.
\emph{ReCAP} denotes the state-based retriever of ReCAP, with actions decoded as a residual on the nearest demonstration.
DINOv2 is the default retriever used in all main experiments.
Best results are \textbf{bold}.
}
\label{tab:retriever}
\small
\begin{tabular}{lccccc}
\toprule
Retriever & Spatial & Object & Goal & Long & Avg. \\
\midrule
\rowcolor{cvprblue!10}
DINOv2 (Default) & \textbf{71.9} & \textbf{76.3} & \textbf{59.5} & \textbf{38.3} & \textbf{61.5} \\
CLIP   & 56.4 & 34.4 & 32.4 & 21.0 & 36.1 \\
ReCAP  & 51.6 & 69.4 & 56.8 & 22.6 & 50.1 \\
\bottomrule
\end{tabular}
\end{table}

\Cref{appx:similarity} shows that the success rate of \ours depends on how closely the retrieved demonstrations match the query.
We therefore examine how the choice of retriever affects \ours by post-training and evaluating it with different retrievers while keeping all other settings unchanged.
We compare our default DINOv2~\cite{oquab2023dinov2} retriever (\cref{subsec:setup}) with a CLIP~\cite{radford2021clip} retriever using global ViT-B/32 image embeddings and the state-based retriever of ReCAP~\cite{park2026recap}, which uses a weighted $\ell_2$ distance over proprioceptive states and decodes actions as a residual on the demonstrations.

As shown in~\cref{tab:retriever}, DINOv2 achieves the highest success rate on all four suites, followed on average by the ReCAP retriever and CLIP.
Since retrieval is restricted to the target task's pool, a useful demonstration should match the query in both scene configuration and stage of execution, consistent with~\cref{fig:distance-quali}.
DINOv2's spatial patch features may capture both the object layout and the robot configuration.
On the other hand, the ReCAP retriever directly matches the robot state but ignores where objects are placed in the scene, while CLIP's global embedding, trained for image--text alignment, discards spatial information and often retrieves demonstrations from a different stage.
Notably, \ours with the ReCAP retriever still outperforms ReCAP itself (38.4\%; \cref{tab:main}), which uses the same retriever, indicating that the gains of \ours do not stem from the retriever alone.
These results also support our choice of DINOv2 as our retrieval method.

\subsection{Robustness to Query Scene Perturbations}
\label{appx:diff-scene}

\begin{table}[t]
\centering
\caption{
\textbf{Success rates (\%) under query perturbations on LIBERO-Plus.}
Policies are post-trained on LIBERO-90 and evaluated on four held-out LIBERO-Plus suites under six perturbation types.
\emph{Clean} denotes standard evaluation without perturbations.
Avg.\ is the success rate pooled over all variants of the four suites.
Best results within each perturbation are \textbf{bold}.
}
\label{tab:libero-plus}

\resizebox{\linewidth}{!}{%
\begin{tabular}{llccccc}
\toprule
Perturbation & Method
& Spatial & Object & Goal & Long & Avg. \\
\midrule

Clean & RICL {\footnotesize \color{blue}{(CoRL25)}}
& 48.2 & 55.8 & 41.3
& 15.1 & 40.1 \\
\rowcolor{cvprblue!10}
& \ours (Ours)
& \textbf{71.9} & \textbf{76.3} & \textbf{59.5}
& \textbf{38.3} & \textbf{61.5} \\
\midrule

Lighting & RICL {\footnotesize \color{blue}{(CoRL25)}}
& 47.6 & 47.1 & 26.5 & 12.8 & 34.0 \\
\rowcolor{cvprblue!10}
& \ours (Ours)
& \textbf{75.3} & \textbf{73.7} & \textbf{43.7}
& \textbf{29.2} & \textbf{56.1} \\
\midrule

Background & RICL {\footnotesize \color{blue}{(CoRL25)}}
& 31.8 & 18.1 & 15.3 & 5.2 & 17.2 \\
\rowcolor{cvprblue!10}
& \ours (Ours)
& \textbf{66.7} & \textbf{56.0} & \textbf{37.4}
& \textbf{27.0} & \textbf{45.9} \\
\midrule

Layout & RICL {\footnotesize \color{blue}{(CoRL25)}}
& 37.4 & 25.1 & 16.9 & 7.4 & 22.3 \\
\rowcolor{cvprblue!10}
& \ours (Ours)
& \textbf{68.8} & \textbf{49.1} & \textbf{36.9}
& \textbf{27.2} & \textbf{46.2} \\
\midrule

Noise & RICL {\footnotesize \color{blue}{(CoRL25)}}
& 18.2 & 13.3 & 11.9 & 3.6 & 11.3 \\
\rowcolor{cvprblue!10}
& \ours (Ours)
& \textbf{30.2} & \textbf{29.6} & \textbf{30.9}
& \textbf{11.4} & \textbf{24.9} \\
\midrule

Robot state & RICL {\footnotesize \color{blue}{(CoRL25)}}
& 20.0 & 13.6 & 13.7 & 5.1 & 12.9 \\
\rowcolor{cvprblue!10}
& \ours (Ours)
& \textbf{28.3} & \textbf{23.6} & \textbf{29.3}
& \textbf{12.0} & \textbf{23.2} \\
\midrule

Camera & RICL {\footnotesize \color{blue}{(CoRL25)}}
& 0.8 & 0.5 & 4.2 & \textbf{0.2} & 1.4 \\
\rowcolor{cvprblue!10}
& \ours (Ours)
& \textbf{1.6} & \textbf{1.8} & \textbf{7.4}
& 0.0 & \textbf{2.7} \\

\bottomrule
\end{tabular}%
}
\end{table}

In our main experiments, the query and the retrieved demonstrations share the same scene distribution.
To assess robustness when the query scene differs from the demonstrations, we evaluate \ours under six perturbation types in LIBERO-Plus~\cite{fei2026liberoplus}: (1) lighting, (2) background, (3) layout, (4) noise, (5) robot initial state, and (6) camera viewpoint.
We exclude the language perturbations since they do not change the query observation.

\Cref{tab:libero-plus} shows that \ours achieves higher average success rates than RICL under all six perturbation types.
Notably, under lighting, background, and layout perturbations, \ours even exceeds RICL's clean performance.
Since layout perturbations preserve the task goal while changing object arrangements, these results suggest that \ours can apply demonstration guidance across different scene configurations.
However, its performance still drops substantially under robot-state changes and camera viewpoint shifts, which we leave for future work.

\subsection{Computational Cost and Efficient Post-Training}
\label{supp:layer_selection}

\begin{table}[t]
  \centering
  \caption{
  \textbf{Training cost and success rates.}
  Average success rates (\%) across four held-out LIBERO suites.
  \# Params: trainable parameters beyond the action head and demonstration-action projector shared by all methods; Memory: training memory for these parameters; PFLOPs: total training compute.
  \ours-Lite attaches the adapters only to the last five of the 16 LLM layers.
  Best results are \textbf{bold}.
  }
  \label{tab:supp_layer_selection}
  \footnotesize
  \setlength{\tabcolsep}{4pt}
  \resizebox{\linewidth}{!}{%
  \begin{tabular}{lcccc}
    \toprule
    Method & \# Params ($\downarrow$) & Memory ($\downarrow$) & PFLOPs ($\downarrow$) & Avg. ($\uparrow$) \\
    \midrule
    RICL {\footnotesize\color{blue}(CoRL25)}
    & 1116.5M & 17.9\,GB & 4826 & 40.1 \\
    \midrule
    \ours-Lite
    & \textbf{2.1M} & \textbf{0.03\,GB} & \textbf{4550} & 57.7 \\
    \rowcolor{cvprblue!10}
    \ours (Ours)
    & 10.4M & 0.17\,GB & 5702 & \textbf{61.5} \\
    \bottomrule
  \end{tabular}%
  }
\end{table}

\begin{table}[t]
  \centering
  \caption{
  \textbf{Inference cost and success rates.}
  Compute and end-to-end latency per policy call, and average success rates (\%) across four held-out LIBERO suites.
  Best results are \textbf{bold}.
  }
  \label{tab:inference-cost}
  \footnotesize
  \setlength{\tabcolsep}{9pt}
  \resizebox{\linewidth}{!}{%
  \begin{tabular}{lccc}
    \toprule
    Method & TFLOPs ($\downarrow$) & Time (ms) ($\downarrow$) & Avg. ($\uparrow$) \\
    \midrule
    RICL {\footnotesize\color{blue}(CoRL25)}
    & \textbf{4.45} & \textbf{272} & 40.1 \\
    \midrule
    \ours-Lite
    & 4.48 & 282 & 57.7 \\
    \rowcolor{cvprblue!10}
    \ours (Ours)
    & 4.57 & 322 & \textbf{61.5} \\
    \bottomrule
  \end{tabular}%
  }
\end{table}

\Cref{fig:post-training-steps} shows that \ours requires fewer post-training steps than the baselines to reach comparable performance.
We further compare the training cost of each method in~\cref{tab:supp_layer_selection}.
By default, \ours applies the backbone LoRA to all linear layers of the vision--language backbone and \compone to every language-model layer.
Compared with RICL, \ours trains 99.1\% fewer additional parameters, while requiring 18.2\% more training compute.

To further reduce the cost of adaptation, we attach both LoRAs only to the last five of the language layers (\emph{\ours-Lite}).
Deep layers are where in-context predictions read task information from the demonstrations~\cite{wang2023label}, and in VLA policies they are also where action prediction is least grounded in the current observation, making them a natural place for additional conditioning~\cite{yang2026uaor}.
Relative to \ours, \ours-Lite reduces training compute by 20\% at a cost of 3.8 percentage points, offering a practical trade-off when training resources are limited.

We also measure the inference cost on a single NVIDIA A100 GPU (\cref{tab:inference-cost}).
Here, end-to-end latency includes both demonstration retrieval and policy inference.
All three models require nearly the same compute per policy call.
Specifically, \ours-Lite approaches RICL's inference latency while achieving a higher average success rate.

\section{Additional Component Analyses}
\label{sec:additional_component_supp}

This section extends the component analyses in~\cref{subsec:ablation}.
We report the ablation results with standard deviations~(\cref{appx:ablation_detail}), implementation details of the design-choice variants~(\cref{appx:compone-design-choice-implementation,appx:comptwo-design-choice-implementation}), and the effect of the reconstruction-loss weight~(\cref{appx:coeff-sweep}).
We then analyze where \comptwo places information in demonstration action tokens~(\cref{appx:dare-information}) and how the shared action head and representations contribute to its gains~(\cref{appx:dare-head}).
Unless otherwise specified, all experiments use GR00T N1.7.

\subsection{Ablation with Standard Deviations}
\label{appx:ablation_detail}

\begin{table}[t]
    \centering
    \footnotesize
    \caption{
    \textbf{Ablation of \ours with standard deviations.}
    Average success rates (\%) across four held-out LIBERO suites.
    We report mean $\pm$ sample standard deviation across three evaluation seeds.
    Detailed results of~\cref{tab:ablation}.
    }
    \label{tab:ablation-detail}

    \resizebox{0.9\linewidth}{!}{%
    \begin{tabular}{cccc}
    \toprule
    \multicolumn{2}{c}{Components} & \multicolumn{2}{c}{VLA Policy} \\
    \cmidrule(lr){1-2} \cmidrule(lr){3-4}
    \compone & \comptwo & GR00T N1.7 & \piofive \\
    \midrule
    \xmark & \xmark & 43.1\std{0.3} & 26.8\std{0.8} \\
    \cmark & \xmark & 46.3\std{0.3} & 32.9\std{1.3} \\
    \xmark & \cmark & 57.7\std{0.8} & 33.6\std{0.9} \\
    \rowcolor{cvprblue!10}
    \cmark & \cmark & \textbf{61.5\std{0.2}} & \textbf{35.0\std{0.8}} \\
    \bottomrule
    \end{tabular}%
    }
\end{table}

\Cref{tab:ablation-detail} reports ablation results in~\cref{tab:ablation} with standard deviations.
On both backbones, the gain from adding each component exceeds the standard deviations across seeds, supporting the contribution of each.
Note that variants adapt the vision--language backbone with LoRA, fully fine-tune the action head, and use the same self-attention masks for context encoding.

\subsection{Implementation of \compone Variants}
\label{appx:compone-design-choice-implementation}
\compone~(\cref{subsec:comp1}) binds each demonstration's action tokens to its own observation and instruction tokens through a dedicated cross-attention pathway with a separate adapter and gradient detachment.
Each \compone variant changes one of these choices while keeping \comptwo and all other settings fixed; results are discussed in~\cref{subsec:ablation}.

\paragraph{Matched LoRA.}
We remove \compone and increase the backbone LoRA rank from 8 to 10 (and $\alpha$ from 16 to 20), adding slightly more trainable parameters than \compone (2.15M vs.\ 1.84M).
This variant tests whether the gain from \compone comes from additional trainable parameters.

\paragraph{Enhanced SA.}
We remove \compone and instead amplify the self-attention in each language layer from each demonstration's action tokens to its own observation and instruction tokens.
At each layer $k$, we add a learnable scalar $\beta_k$, initialized to zero, to the corresponding attention logits:
\begin{equation}
\tilde{S}^{k}_{a_i \rightarrow [o_i;\, l_i]} = S^{k}_{a_i \rightarrow [o_i;\, l_i]} + \beta_k,
\end{equation}
where $S^{k}_{a_i \rightarrow [o_i;\, l_i]}$ denotes the attention logits from the action tokens $a_i$ of demonstration $i$ to its observation and instruction tokens $o_i$ and $l_i$ at layer $k$.
All other attention logits remain unchanged.
This variant tests whether amplifying the existing self-attention can replace a dedicated pathway.

\paragraph{Shared attention.}
We remove the \compone LoRA $\Delta W^{\mathrm{DB}}_k$ and the stop-gradient in \cref{eq:demobind-proj}, so that \compone computes its cross-attention with the same query, key, value, and output projections as each layer's self-attention, \ie, $W^{\mathrm{DB}}_k = W_k + \Delta W^{\mathrm{b}}_k$.
The hidden states fed to \compone remain detached, but the backbone LoRA $\Delta W^{\mathrm{b}}_k$ now receives gradients from both self-attention and \compone.
This variant tests whether \compone needs parameters separate from the backbone.

\paragraph{W/o grad. detach.}
We keep the \compone LoRA but remove the stop-gradient in \cref{eq:demobind-proj}, \ie, $W^{\mathrm{DB}}_k = W_k + \Delta W^{\mathrm{b}}_k + \Delta W^{\mathrm{DB}}_k$, and no longer detach the hidden states fed to \compone.
Gradients from \compone thus flow into the backbone through both the backbone LoRA $\Delta W^{\mathrm{b}}_k$ and the hidden states.
This variant tests whether isolating \compone's gradients from the backbone matters.

\subsection{Implementation of \comptwo Variants}
\label{appx:comptwo-design-choice-implementation}
\comptwo~(\cref{subsec:comp2}) reconstructs each demonstration action only from its preceding features $\mathbf{C}_i$~(\cref{eq:context}), which can attend to the action tokens through full-context attention.
We call recovering $a_i$ \emph{reconstruction} when the features used can attend to its action tokens and \emph{prediction} when they cannot.
The two prediction variants change the attention and the other two change the readout, while keeping \compone and the rest of the post-training setup unchanged; the query always reads the full $\mathbf{C}_q$.
Results are discussed in~\cref{subsec:ablation}.

\paragraph{Pred.\ w/o context.}
We predict each demonstration action from features obtained by encoding its observation and instruction alone, $\bar{\mathbf{C}}_i = [\bar{\mathbf{c}}^{o}_i; \bar{\mathbf{c}}^{l}_i]$, in place of $\mathbf{C}_i$:
\begin{equation}
\mathcal{L}^{i}_{\mathrm{r}} = \mathcal{L}_{\pi_\theta}\big(a_i;\, \bar{\mathbf{C}}_i\big).
\end{equation}
This variant tests whether the gain of \comptwo comes merely from additional action supervision on the demonstrations.
It performs much worse than \ours~(\cref{fig:comptwo-design-choice}), so action supervision alone does not explain this gain.

\paragraph{Pred.\ w/ context.}
We predict each demonstration action from features $\hat{\mathbf{C}}_i$ obtained by restricting the full-context attention to $\mathbf{C}_i$.
Each position of $\mathbf{C}_i$ then attends only to positions within $\mathbf{C}_i$ and not to any later position, including the target action tokens:
\begin{equation}
\mathcal{L}^{i}_{\mathrm{r}} = \mathcal{L}_{\pi_\theta}\big(a_i;\, \hat{\mathbf{C}}_i\big).
\end{equation}
Unlike \emph{Pred.\ w/o context}, $\hat{\mathbf{C}}_i$ still covers the preceding demonstrations, so this loss treats each demonstration as a query with these demonstrations as its context.
This variant tests whether the preceding features need full-context attention, which lets them attend to $a_i$.

\paragraph{Local readout.}
We keep full-context attention but read only the demonstration's own observation and instruction features in $\mathbf{C}_i$:
\begin{equation}
\mathcal{L}^{i}_{\mathrm{r}} = \mathcal{L}_{\pi_\theta}\big(a_i;\, [\mathbf{c}^{o}_i; \mathbf{c}^{l}_i]\big).
\end{equation}
These features can still attend to $a_i$ but exclude the features of the preceding demonstrations.
This variant tests whether reconstruction benefits from reading the preceding context, as the query does.

\paragraph{W/ target act.\ tokens.}
We keep full-context attention and add the target action tokens $\mathbf{c}^{a}_i$ to the readout:
\begin{equation}
\mathcal{L}^{i}_{\mathrm{r}} = \mathcal{L}_{\pi_\theta}\big(a_i;\, [\mathbf{C}_i; \mathbf{c}^{a}_i]\big).
\end{equation}
Since these tokens encode $a_i$, the head can recover it from them directly, so the preceding features are no longer required to carry it~(\cref{appx:dare-information}).
This variant tests whether excluding the target action tokens from the readout matters.

\subsection{Weighting Coefficient Sweep}
\label{appx:coeff-sweep}
\begin{figure}
    \centering
    \includegraphics[width=\linewidth]{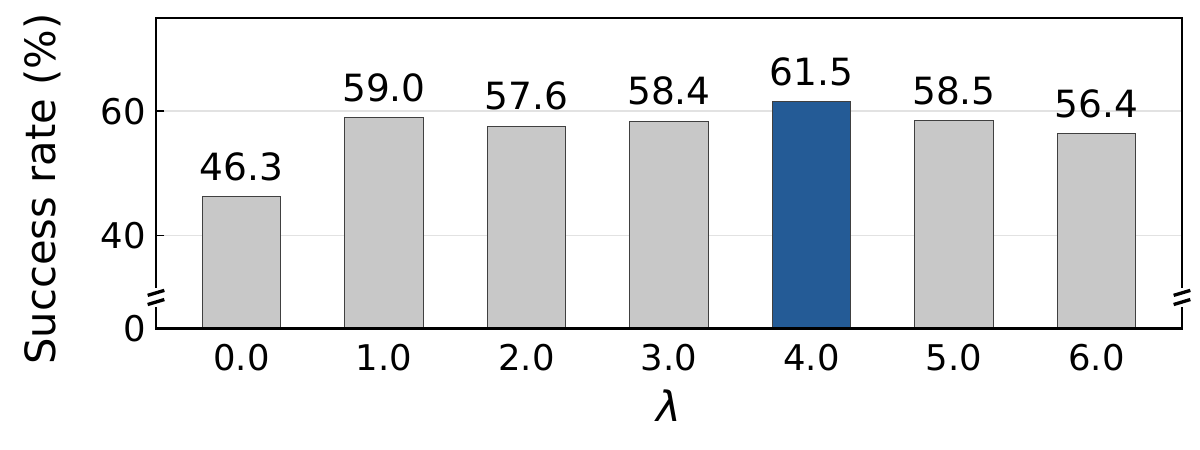}
    \caption{
    \textbf{Effect of the weighting coefficient $\lambda$.}
    Average success rates (\%) across four held-out LIBERO suites.
    Setting $\lambda=0.0$ disables \comptwo.
    Blue indicates $\lambda=4.0$, which achieves the highest success rate.
    }
    \label{fig:lambda-sweep}
\end{figure}
We use $\lambda=4$ by default, which weights the query-action loss and each demonstration reconstruction loss equally ($\lambda/N=1.0$ in \cref{eq:final-loss}), and keep this value fixed for \piofive, RoboTwin 2.0, and real-world experiments.
To examine sensitivity to this choice, we sweep $\lambda$ on LIBERO with GR00T N1.7.
As shown in~\cref{fig:lambda-sweep}, \comptwo stays high across all tested $\lambda$, consistently outperforming training without \comptwo ($\lambda=0.0$) and the strongest baseline (\cref{tab:main}).

\subsection{Where \comptwo Places Information from Demonstration Action Tokens}
\label{appx:dare-information}

Our analysis suggests that \comptwo makes the observation and instruction features carry the information in demonstration action tokens.
Linear probing shows that each demonstration's observation and instruction features, the part of the preceding features specific to that demonstration, encode its action.
Readout masking shows that \ours maintains its success rate without reading demonstration action tokens while the other variants drop sharply.

\paragraph{Linear probing on vision--language backbone features.}

\begin{table}[t]
    \centering
    \caption{
    \textbf{Linear probing of demonstration actions.}
    Coefficient of determination ($R^2$) for linearly predicting each demonstration's action from its observation and instruction features.
    $\Delta$ denotes the increase from full-context attention.
    Best results are \textbf{bold}.
    }
    \label{tab:dare-linear-probe}

    \small
    \setlength{\tabcolsep}{5pt}
    \resizebox{\linewidth}{!}{%
    \begin{tabular}{lccc}
        \toprule
        Variant & Before attn. & After attn. & $\Delta$ \\
        \midrule
        w/o \compone and \comptwo & 0.674 & 0.828 & +0.154 \\
        Pred.\ w/ context         & 0.664 & 0.818 & +0.154 \\
        w/ target act.\ tokens    & 0.676 & 0.880 & +0.204 \\
        \rowcolor{cvprblue!10}
        \ours (Ours)                    & \textbf{0.687} & \textbf{0.988} & \textbf{+0.301} \\
        \bottomrule
    \end{tabular}%
    }
\end{table}
\comptwo is designed to make the features preceding each demonstration action absorb that action through full-context attention (\cref{subsec:comp2}).
To verify this, we use linear probing~\cite{alain2017linearprobe}, which trains a linear model on frozen features to decode specific information (here, demonstration actions).
Because the probe is linear, accurate prediction indicates that the information is readily accessible in the features.
We compare \ours with \emph{w/o \compone and \comptwo}, which removes both proposed components from \ours~(\cref{tab:ablation}), and two \comptwo variants, \emph{Pred.\ w/ context} and \emph{w/ target act.\ tokens}~(\cref{appx:comptwo-design-choice-implementation}).

We fit probes that predict each demonstration's action from its observation and instruction features, before and after full-context attention, on demonstration data from the four held-out LIBERO suites (\cref{tab:dare-linear-probe}).
We report the coefficient of determination $R^2$, which is 1 for perfect prediction and 0 for always predicting the mean action.
Before attention, the features cannot see the action, and all variants show comparable $R^2$.
After attention, \ours achieves the highest $R^2$ among all variants by a large margin.
These results suggest that excluding the target action tokens from the readout places information in demonstration action tokens in the observation and instruction features, which the shared action head also reads for query-action prediction.

\paragraph{Masking demonstration action tokens in the action-head readout.}

\begin{table}[t]
\centering
\caption{
\textbf{Effect of masking demonstration action tokens from the action-head readout.}
Average success rates (\%) across four held-out LIBERO suites.
\emph{Masked} prevents the action head from attending to demonstration action tokens at inference.
\emph{Unmasked} uses the standard readout.
$\Delta$ denotes \emph{Masked} minus \emph{Unmasked}.
Best results are \textbf{bold}.
}
\label{tab:readout-mask}
\small
\setlength{\tabcolsep}{5pt}
\resizebox{\linewidth}{!}{%
\begin{tabular}{lccc}
\toprule
Method & Unmasked & Masked & $\Delta$ \\
\midrule
w/o \compone and \comptwo & 43.1 & 27.7 & $-$15.4 \\
w/ target act.\ tokens    & 57.4 & 28.1 & $-$29.3 \\
\rowcolor{cvprblue!10}
\ours (Ours)              & \textbf{61.5} & \textbf{62.8} & \textbf{+1.3} \\
\bottomrule
\end{tabular}%
}
\end{table}

The linear probing results suggest that \comptwo makes the observation and instruction features encode demonstration actions.
We next test whether the action head can use this information for query-action prediction.
To this end, we prevent the action head from reading all demonstration action tokens after full-context attention at inference, so that it can obtain information in them only through the remaining features.

As shown in~\cref{tab:readout-mask}, masking does not lower the success rate of \ours, whereas both variants drop sharply.
Building on the linear probing results, this suggests that \ours stores information on demonstration action tokens in the remaining features in a form that its action head can use, whereas the variants still depend on the action tokens.
Since \emph{w/ target act.\ tokens} differs from \ours only in its reconstruction readout, excluding the target action tokens from the readout is key to this behavior, as intended in~\cref{subsec:comp2}.

\subsection{Contributions of the Shared Action Head and Representations}
\label{appx:dare-head}

Our analysis suggests that \ours improves both the demonstration representations and how the action head reads them.
Removing either head sharing or reconstruction gradients to the backbone lowers performance.
Retraining heads on frozen representations shows that the \ours representation and the \comptwo loss for head training each improve success rates.

\paragraph{Effects of action-head sharing and reconstruction gradients.}

\begin{table}[t]
\centering
\caption{
\textbf{Effect of action-head sharing and reconstruction gradients in \comptwo.}
Average success rates (\%) across four held-out LIBERO suites.
Best results are \textbf{bold}.
}
\label{tab:jointsupervision-comptwo}
\small
\begin{tabular}{lccccc}
\toprule
Method & Spatial & Object & Goal & Long & Avg. \\
\midrule
Separate heads     & 68.8 & 69.2 & 49.2 & 35.4 & 55.7 \\
Stop-grad.\ recon. & 45.8 & 57.6 & 45.2 & 23.8 & 43.1 \\
\rowcolor{cvprblue!10}
\ours (Ours)              & \textbf{71.9} & \textbf{76.3} & \textbf{59.5} & \textbf{38.3} & \textbf{61.5} \\
\bottomrule
\end{tabular}
\end{table}

\comptwo shares the action head between reconstruction and query-action prediction and lets reconstruction gradients update the backbone (\cref{subsec:comp2}).
To examine both choices, we compare \ours with two variants (\cref{tab:jointsupervision-comptwo}): \emph{Separate heads}, which uses distinct action heads for demonstration reconstruction and query-action prediction, and \emph{Stop-grad.\ recon.}, which prevents reconstruction gradients from updating the backbone.

Both variants underperform \ours on every suite.
The lower average success rate of \emph{Separate heads} suggests that sharing the head helps transfer what is learned from reconstruction to query-action prediction.
Stop-grad.\ recon.\ performs no better than \ours without \comptwo (46.3\%; \cref{tab:ablation}), suggesting that reconstruction gradients to the backbone are important in joint post-training.

\paragraph{Retraining the action head on frozen representations.}

\begin{table}[t]
    \centering
    \caption{
    \textbf{Retraining the action head on frozen representations.}
    Average success rates (\%) across four held-out LIBERO suites.
    Each row freezes the representation of the listed policy, and each column trains a new action head on it with the given loss.
    Best results are \textbf{bold}.
    }
    \label{tab:frozen-rep}

    \small
    \setlength{\tabcolsep}{5pt}
    \begin{tabular}{lcc}
        \toprule
        & \multicolumn{2}{c}{Head training loss} \\
        \cmidrule(lr){2-3}
        Frozen representation & Query & Query + \comptwo \\
        \midrule
        w/o \compone and \comptwo & 44.3 & 55.5 \\
        \rowcolor{cvprblue!10}
        \ours (Ours)                    & \textbf{52.9} & \textbf{61.3} \\
        \bottomrule
    \end{tabular}
\end{table}

\comptwo trains demonstration representations and the shared action head jointly (\cref{subsec:comp2}), so its gains may come from either.
To compare the learned representations under matched head training, we freeze each trained policy up to full-context attention and retrain its action head from the pretrained initialization.
We train the head either with the query loss alone or together with the \comptwo loss, so that the representations are compared under identical head training.
As shown in~\cref{tab:frozen-rep}, both the frozen representation and the head training loss affect the success rate.
With either head training, the \ours representation outperforms the representation \emph{without \compone and \comptwo}.
Adding the \comptwo loss to head training improves the success rate with both representations.
These results suggest that \ours improves both the representation and how the action head reads it, consistent with sharing the head between reconstruction and query-action prediction (\cref{subsec:comp2}).

\section{Limitations and Future Work}
\label{appx:limitations}

\ours effectively performs task adaptation through VLA ICL and outperforms state-of-the-art methods even when the retrieval pool includes demonstrations from other tasks. However, its performance degrades compared to when the pool is restricted to the target task, suggesting limitations in leveraging demonstrations across tasks.
Future work could explore how policies can transfer relevant information from similar demonstrations of other tasks to adapt to a target task.
Additionally, while \ours improves the utilization of multimodal demonstration information, corrupting demonstration observations or instructions still leads to smaller performance drops on average than corrupting actions, suggesting room for further improvement in leveraging observation and instruction information.

\end{document}